\documentclass{article}

\usepackage{iclr2027_conference,times}

\usepackage[utf8]{inputenc}
\usepackage[T1]{fontenc}
\usepackage{hyperref}
\usepackage{url}
\usepackage{booktabs}
\usepackage{array}
\usepackage{multirow}
\usepackage{colortbl}
\usepackage{amsfonts}
\usepackage{amssymb}
\usepackage{nicefrac}
\usepackage{microtype}
\usepackage{xcolor}
\usepackage{newunicodechar}
\usepackage{graphicx}
\usepackage{wrapfig}
\usepackage{capt-of}
\usepackage{fvextra}
\usepackage{algorithm}
\usepackage[noend]{algpseudocode}
\usepackage{amsmath}
\usepackage{adjustbox}
\usepackage[most]{tcolorbox}

\RecustomVerbatimEnvironment{verbatim}{Verbatim}{breaklines=true,breakanywhere=true}
\newunicodechar{’}{\textquoteright}
\definecolor{revisiondarkred}{RGB}{0,0,0}
\newcommand{\rev}[1]{#1}
\newenvironment{revision}{}{}
\newcommand{\smallstd}[1]{{\normalfont\fontsize{5.6}{6.2}\selectfont$\pm$#1}}
\newif\ifrebuttalhighlight
\rebuttalhighlightfalse

\ifrebuttalhighlight
\newtcolorbox{rebuttalchange}{
  enhanced,
  breakable,
  colback=yellow!30,
  colframe=yellow!30,
  boxrule=0pt,
  arc=0pt,
  left=2pt,
  right=2pt,
  top=2pt,
  bottom=2pt,
  before skip=3pt,
  after skip=3pt
}

\newtcolorbox{rebuttalfloat}{
  enhanced,
  colback=yellow!30,
  colframe=yellow!30,
  boxrule=0pt,
  arc=0pt,
  left=2pt,
  right=2pt,
  top=2pt,
  bottom=2pt,
  before skip=3pt,
  after skip=3pt
}
\else
\newenvironment{rebuttalchange}{}{}
\newenvironment{rebuttalfloat}{}{}
\fi

\graphicspath{{fig/}}

\title{Self-Taught Policy Improvement for Vision-Language Game Agents}

\author{%
\begin{tabular}{@{}l@{}}
\bfseries
Zhengcheng Wang\textsuperscript{1},\enspace
Jiahao Wu\textsuperscript{1},\enspace
Ka Yiu Lee\textsuperscript{2},\enspace
Xianliang Wang\textsuperscript{1},\enspace
Wenhao Yu\textsuperscript{3},\\[2pt]
\bfseries
Xinyi Yang\textsuperscript{1},\enspace
Wentao Zhou\textsuperscript{4},\enspace
Zhe Ni\textsuperscript{1},\enspace
Hanlin Yang\textsuperscript{1},\enspace
Liwen Zhu\textsuperscript{1},\enspace
Weiming Liu\textsuperscript{1},\\[2pt]
\bfseries
Stefano V. Albrecht\textsuperscript{2},\enspace
Yitao Liang\textsuperscript{5},\enspace
Haobo Fu\textsuperscript{1}\thanks{Corresponding author.} \\[8pt]
\normalfont\mdseries\fontsize{10}{13}\selectfont
\textsuperscript{1}Tencent \\[1pt]
\normalfont\mdseries\textsuperscript{2}Nanyang Technological University \\[1pt]
\normalfont\mdseries\textsuperscript{3}Department of Computer Science and Engineering, The Chinese University of Hong Kong \\[1pt]
\normalfont\mdseries\textsuperscript{4}Fudan University \quad
\textsuperscript{5}Peking University
\end{tabular}%
}

\iclrfinalcopy

\begin{document}

\maketitle
\lhead{}
\renewcommand{\headrulewidth}{0pt}

\begin{abstract}
Vision-language models (VLMs) have achieved strong performance on visual question answering (QA), yet they are ineffective at playing games directly from raw pixels. This gap stems from a fundamental mismatch: VLM pretraining is centered on image-grounded QA, whereas game playing requires goal-directed action generation, which is far outside the pretraining distribution. Compared with raw action generation, in-game reasoning about the visual scene is structurally closer to image QA. Based on this insight, we propose a self-taught policy improvement framework that uses reasoning tokens, rather than action tokens, as the primary alignment target for VLM post-training in games, \rev{without requiring human-annotated expert trajectories}. Concretely, we first generate high-quality, state-grounded traces by rolling out the initial policy with privileged environment state information injected into the prompt, then distill these traces back into a pixel-only policy; iterating this rollout-and-distillation loop progressively improves reasoning and decision-making. Extensive experiments on ProcGen-bigfish, MiniHack and Crafter show that our approach produces higher-quality reasoning and higher-reward trajectories, offering a competitive alternative to expert-supervised imitation and reward-driven reinforcement learning for post-training VLMs in games.

\end{abstract}

\section{Introduction}
\label{sec:intro}

\begin{figure*}[t]
\centering
\includegraphics[width=0.9\textwidth]{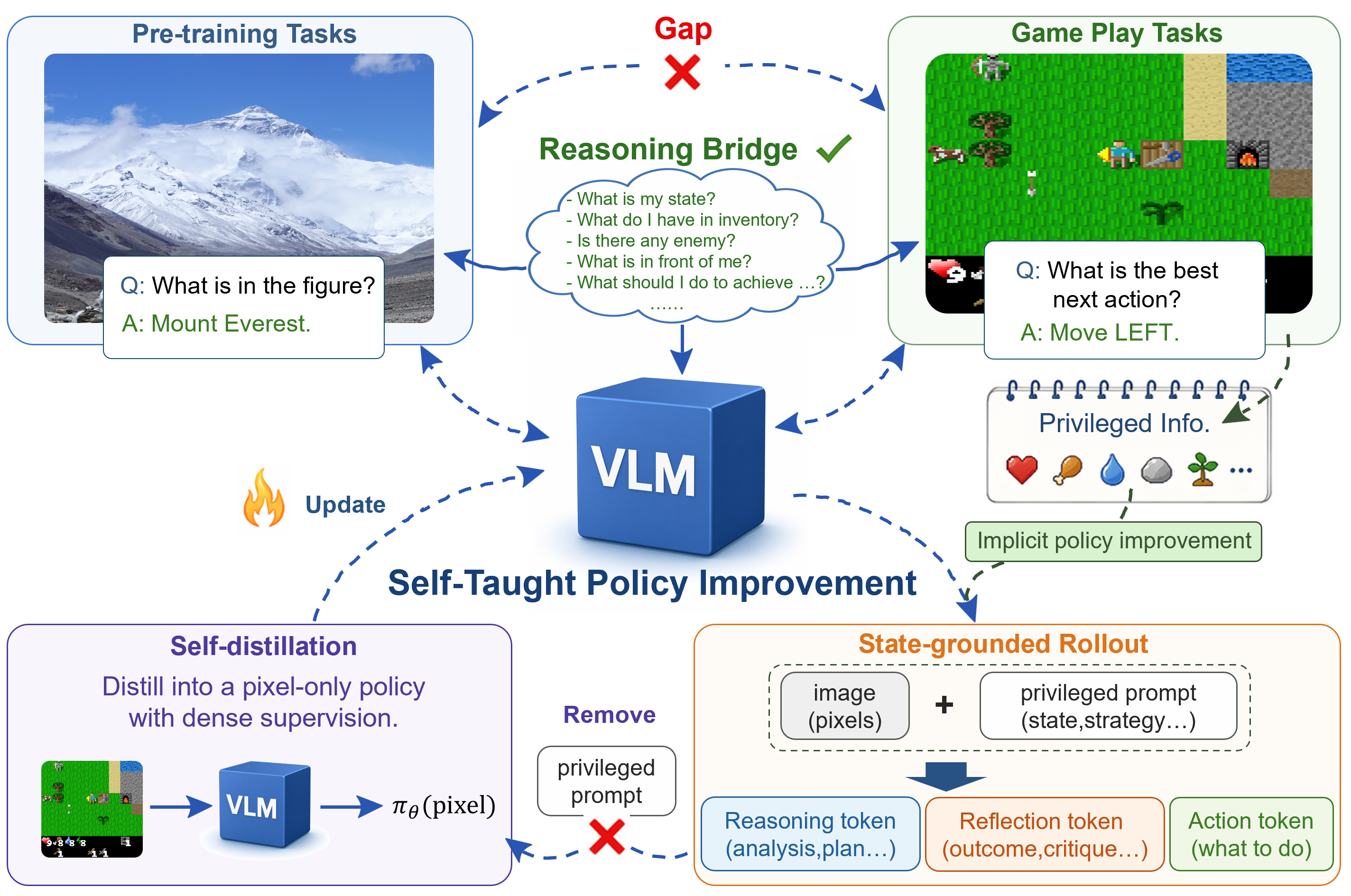}
\vspace{-0.6em}
\caption{\textbf{Method overview. }VLMs excel at visual QA but are weak at action generation in games, leaving a gap between pretraining and game playing. In-game reasoning can bridge this gap. Our \textbf{Self-Taught Policy Improvement (STPI)} framework alternates between state-grounded rollout, where privileged prompts elicit high-quality reasoning, reflection, and action tokens, and self-distillation, where these traces are distilled into a pixel-only policy.}
\label{fig:overview}
\vspace{-1.0em}
\end{figure*}

\vspace{-0.8em}
Vision-language models (VLMs) have achieved remarkable success in visual question answering (QA) and multi-modal understanding~\citep{alayrac2022flamingo,li2023blip,achiam2023gpt}, yet as game agents, even state-of-the-art models often select invalid or suboptimal actions from raw pixels~\citep{zhang2025videogamebench,chen2024can}. The root cause is that VLM pretraining is centered on image QA, which requires perception and language generation rather than action generation~\citep{zhang2026vlm4vla,zitkovich2023rt,kumar2024open,grigsby2025vlm,huang2025thinkact,liu2025bridge}, placing sequential game decisions far outside the pretraining distribution. Notably, in-game reasoning over the current state is structurally close to image QA, a task VLMs already excel at, and stronger reasoning is known to boost downstream performance~\citep{yao2022react, shinn2023reflexion}. This motivates shifting the post-training target from action tokens to reasoning tokens, turning the VLM's pre-trained strength into a bridge between visual QA and game play.

Most existing approaches do not exploit this insight. Supervised fine-tuning (SFT) methods imitate expert actions from large collections of state-action pairs~\citep{tan2025lumine,bolton2025sima,chen2025combatvla}, which requires costly \rev{human-labeled state--action data} and often overfits demonstrations without grasping the game logic~\citep{NEURIPS2019_94701864,baker2022video}. Reinforcement learning (RL) methods learn from environment interaction~\citep{zhai2024fine,wang2025seenav,luo2025gui,tong2025game}, but sparse rewards provide little guidance for reasoning, so policies tend to capture action patterns without understanding why they succeed~\citep{geirhos2020shortcut,wang2025vagen}. 

Self-taught learning, where a model improves from supervision generated by itself~\citep{zelikman2022star,shenfeld2026self}, offers a strong alternative to SFT and RL that aligns naturally with a reasoning-centric view. By training on the model's own reasoning traces, it directly exercises the pre-trained language-side capability that VLMs already possess, \rev{without expert demonstrations} or environment rewards. However, existing self-taught methods are mostly language-only and rely on model-internal or outcome-level signals, leaving reasoning ungrounded in the environment.

The key question we address is therefore \emph{how to make self-taught learning viable for VLM agents}, which requires grounding the model's own reasoning in the actual environment without external \rev{trajectory labels} or hand-crafted reward. Many agentic settings, such as simulators, tool-augmented pipelines and games, expose privileged information about the environment \emph{at training time} that is hidden from the agent after training. Based on this insight, we propose \textbf{STPI}, a \textbf{S}elf-\textbf{T}aught \textbf{P}olicy \textbf{I}mprovement framework to train VLM-based agents for sequential decision tasks in games (see Figure~\ref{fig:overview}). During rollouts, STPI injects privileged information such as the engine's game state into the prompt so that the VLM produces grounded reasoning and actions. These high-quality, reasoning-rich trajectories are then distilled back into a pixel-only policy. Iterating rollout and distillation, which can be viewed as generalized policy iteration with privileged rollouts as implicit improvement and distillation as projection, progressively improves reasoning and action quality. 

We evaluate the proposed method on three pixel-only games of increasing complexity: ProcGen-bigfish~\citep{cobbe2020procgen}, MiniHack~\citep{samvelyan2021minihack} and Crafter~\citep{matthews2024craftax}. Across all three games, STPI outperforms the proprietary Gemini-3.5-flash and trained baselines (SFT~\citep{tan2025lumine}, GRPO~\citep{shao2024deepseekmath}, GiGPO~\citep{feng2025group}) on game metrics, generally reduces reasoning hallucination, and needs far less training data than RL baselines.

\section{Related Work}
\label{sec:related}

\textbf{Supervised Imitation for Vision-Language Game Agents. } A dominant approach is SFT on expert state-action trajectories~\citep{bolton2025sima,chen2025combatvla}, e.g., Lumine~\citep{tan2025lumine}, JARVIS-VLA~\citep{li2025jarvis} and OmniJARVIS~\citep{wang2024omnijarvis}, which requires large-scale annotated data and curated pipelines and mainly copies behavioral patterns rather than the underlying game logic, generalizing poorly beyond data coverage. STPI removes the need for annotated trajectories by generating data through state-grounded rollouts.

\textbf{Reinforcement Learning for Vision-Language Game Agents. } RL methods such as RL4VLM~\citep{zhai2024fine} and G1~\citep{chen2025g1} learn reasoning and actions through environment interaction~\citep{liu2025aligngap}, but their sparse rewards provide little guidance for reasoning and do not align reasoning with environment states~\citep{wang2025vagen,zhang2025r1,han2026bridging}. STPI instead provides dense reasoning-level supervision grounded in true states.

\textbf{Modular Game Agents. } Another line of work tackles complex game tasks through modular systems or harness design~\citep{qin2024mp5,wang2023describe,li2024optimus}, e.g.\ MP5 decomposes tasks into perception, planning, execution and verification modules~\citep{qin2024mp5}; such approaches require significant system engineering and do not develop integrated reasoning within a single VLM. STPI instead improves reasoning, reflection and action in one end-to-end policy.

\textbf{Self-Taught/Distilled Learning Paradigms. } \emph{Self-taught} paradigms let a model improve from self-generated supervision: STaR~\citep{zelikman2022star} bootstraps reasoning via outcome filtering, while iterative refinement~\citep{madaan2023self} and self-distillation~\citep{shenfeld2026self, liu2024mind, zhao2026self} make the model its own teacher, sometimes through privileged contexts. These methods are developed mainly for language-only settings and rely on model-internal or outcome-level signals that carry no new information about environment dynamics, leaving VLM reasoning ungrounded and prone to over-compression~\citep{kim2026does}. Recent self-distilled RL differs in where the teacher signal enters: SDPO~\citep{hubotter2026sdpo} builds an on-policy self-teacher from output-side environment feedback and optimizes a logit-level distillation objective, and Self-Distilled RLVR~\citep{yang2026selfdistilledrlvr} keeps environment reward for the update direction while using privileged evidence only for token credit assignment. We instead introduce \emph{state-grounded self-taught learning}, which injects privileged state on the input side to produce reusable reasoning--action traces and trains with SFT. It is thus complementary: it suits settings with rich privileged state, whereas RL-based variants offer on-policy exploration and learning from failures.

\section{Methodology}
\label{sec:method}

Our goal is to enable a VLM to play games from raw pixels through self-teaching, by closing the gap between image-grounded QA pretraining and goal-directed action generation. The key idea is to treat in-game reasoning as a bridge between pixels and actions, so that the VLM's pretrained capability on language-side reasoning transfers to decision-making from visual inputs. Our framework first uses privileged environment state information during training to elicit high-quality reasoning traces, and then distills these traces into a policy that operates on vision-language inputs. By iteratively performing state-grounded rollout and self-distillation, the model transfers its reasoning ability from language tokens to vision-language tokens, resulting in improved action decisions from raw pixels.

\subsection{Problem Setup}
We formulate visual-input game play as a partially observable Markov decision process (POMDP) $(\mathcal{S}, \mathcal{O}, \mathcal{A}, P, R, \gamma)$~\citep{wang2025vagen}, with latent state $s$, observation $o = (o^{\mathrm{img}}, o^{\mathrm{prompt}})$ that pairs the current game screenshot with a basic textual prompt, and action $a$. The prompt may include a short textual action--outcome history, as in MiniHack, but never includes past images or privileged state at test time. The agent is a VLM policy $\pi_\theta(a_t \mid o_t)$ with parameters $\theta$, and $R(s_t, a_t)$ is the task reward. Privileged true state $s$ is available during training but not at test time. Extending the policy to visual observation histories is left for future work. The canonical RL objective over this POMDP is the expected discounted return $J(\pi_\theta) = \mathbb{E}_{\tau \sim \pi_\theta} [ \sum_{t=0}^{T} \gamma^t R(s_t, a_t) ]$, typically maximized via policy gradient or actor--critic updates.

\subsection{Overview}
\label{sec:overview}

Our method follows an iterative procedure $\pi_{\theta_{k+1}} = \mathcal{P}(\mathcal{I}(\pi_{\theta_k}))$, summarized in Algorithm~\ref{alg:spi_operator}: $\mathcal{I}$ constructs an augmented policy using privileged information (Sections~\ref{sec:state_grounding}--\ref{sec:rollout}) and $\mathcal{P}$ projects it back via self-distillation (Section~\ref{sec:distillation}).

\paragraph{A grounded-executability proxy for $J$.} Rather than optimizing $J$ through $R$ as in RL, STPI pursues policy improvement via self-distillation over an augmented policy. To link this procedure back to the RL objective, we introduce a tractable per-step proxy $\tilde J$ that decomposes the sparse return into two observable factors within $\tilde R$---reasoning groundedness and action feasibility:
\begin{equation}
\label{eq:proxy_def}
\tilde J(\pi) \;:=\; \mathbb{E}_{\tau \sim \pi}\!\left[\sum_{t=0}^{T} \tilde R_t\right],
\qquad
\tilde R(o_t, w_t, a_t, s_t, z_t) \;:=\; \lambda_1\, Q(w_t, s_t) \;+\; \lambda_2\, \mathbf 1[z_t = \text{success}]
\end{equation}
where $Q(w_t, s_t) \in [0,1]$ measures how faithfully the reasoning trace $w_t$ matches $s_t$ (detailed in Section~\ref{sec:rollout}), $z_t$ is the environment outcome indicating whether the action $a_t$ is successful, and $\lambda_1, \lambda_2 > 0$ are balance coefficients; while $\tilde R$ is used only for analysis, its hardened 0/1 indicator $\mathbf 1[Q \ge \tau]\cdot\mathbf 1[z = \text{success}]$ is the practical per-step rollout filter $\mathcal{G}$ (detailed in Section~\ref{sec:rollout}) that selects transitions for self-distillation. Three mild monotonicity intuitions---better reasoning yields better actions, successful execution is near-necessary for positive $R$, and step-level assessment alleviates credit assignment---together imply the approximate ordering preservation $\tilde J(\pi_1) \ge \tilde J(\pi_2) \Rightarrow J(\pi_1) \gtrsim J(\pi_2)$, which we take as a working assumption (the \emph{ordering assumption}) rather than a proven implication.

\begin{algorithm}[t]
\caption{State-Grounded Self-Taught Policy Improvement (STPI)}
\label{alg:spi_operator}
\begin{algorithmic}[1]
\Require Initial policy $\pi_{\theta_0}$, environment $\mathcal{E}$, iteration number $K$
\For{$k = 0, 1, \dots, K-1$}

    \State \textbf{// Implicit Policy Improvement via $\mathcal{I}$ :} $\pi_{\theta_k}^{+} \leftarrow \mathcal{I}(\pi_{\theta_k}) := \pi_{\theta_k}(a \mid \phi(o, s))$

    \State \textbf{// State-Grounded Rollout}
    \State $\mathcal{D}_k^{(1)} \leftarrow \emptyset$, $\mathcal{D}_k^{(2)} \leftarrow \emptyset$
    \For{each episode, initialize $(o_0,s_0)$ and $t \leftarrow 0$}
        \While{$t < T$}
            \State \textbf{Stage 1:} $(w_t, a_t) \sim \pi_{\theta_k}^{+}(\cdot \mid o_t, s_t)$
            \State Execute $a_t$, observe $z_t$, $o_{t+1}$, $s_{t+1}$
            \If{$z_t = \text{success}$}
                \If{$Q(w_t, s_t) \geq \tau$} $\mathcal{D}_k^{(1)} \leftarrow \mathcal{D}_k^{(1)} \cup \{(o_t, w_t, a_t)\}$
                \EndIf
                \State $t \leftarrow t+1$
            \Else
                \State \textbf{Stage 2:} $(\tilde{s}_{t+1}, c_t, \hat{w}_{t+1}, \hat{a}_{t+1}) \sim \pi_{\theta_k}^{+}(\cdot \mid o_{t+1}, s_{t+1}, w_t, a_t, z_t)$
                \State Execute $\hat{a}_{t+1}$, observe $\hat{z}_{t+1}$, $o_{t+2}$, $s_{t+2}$
                \If{$Q(\hat{w}_{t+1}, s_{t+1}) \geq \tau \;\wedge\; \hat{z}_{t+1} = \text{success}$}
                    \State $\mathcal{D}_k^{(2)} \leftarrow \mathcal{D}_k^{(2)} \cup \{(o_{t+1},w_t,a_t,z_t,\tilde{s}_{t+1},c_t,\hat{w}_{t+1},\hat{a}_{t+1})\}$
                \EndIf
                \State $t \leftarrow t+2$
            \EndIf
        \EndWhile
    \EndFor
    \State $\mathcal{D}_k \leftarrow \mathcal{D}_k^{(1)} \cup \mathcal{D}_k^{(2)}$

    \State \textbf{// Projection (Self-Distillation) via $\mathcal{P}$}
    \State Strip privileged-state fields from the prompts in $\mathcal{D}_k$ to get $\tilde{\mathcal{D}}_k$
    \State Construct $\mathcal{D}_{\text{replay}}^{(k)} \leftarrow \bigcup_{j=0}^{k-1} \text{Sample}(\tilde{\mathcal{D}}_j,\; \alpha \cdot \beta^{k-j-1})$
    \State $\mathcal{D}_k^{\text{final}} \leftarrow \tilde{\mathcal{D}}_k \cup \mathcal{D}_{\text{replay}}^{(k)}$
    \State $\pi_{\theta_{k+1}} \leftarrow \arg\min_\pi \mathbb{E}_{(x,y)\sim \mathcal{D}_k^{\text{final}}} [-\log \pi(y \mid x)]$
\EndFor

\State \Return $\pi_{\theta_K}$
\end{algorithmic}
\end{algorithm}

\subsection{Implicit Policy Improvement via State Grounding}
\label{sec:state_grounding}
To deal with the partial observability in game play, we augment the policy during training by injecting game strategies and ground-truth state information from the game engine into the prompts. Given a base policy $\pi_\theta(a \mid o)$, we define the augmented policy as $\pi_\theta^{+}(a \mid o, s) := \pi_\theta(a \mid \phi(o, s))$, where $\phi(o, s)$ denotes a prompt-based augmentation that injects state information and strategy guidance into the VLM input while keeping $\theta$ fixed.

\subsection{State-Grounded Rollout with Reasoning and Reflection}
\label{sec:rollout}

We roll out the augmented policy $\pi_\theta^{+}$; each step has two stages:

\paragraph{(1) Reasoning and Action.} It outputs reasoning and a consistent action $(w_t, a_t) \sim \pi_\theta^{+}(\cdot \mid o_t, s_t)$.

\paragraph{(2) Conditional Reflection and Correction.} Executing $a_t$ advances the environment to $(o_{t+1},s_{t+1})$. If the action succeeds, the next decision starts normally from this new state. If it fails, the model reflects on the resulting frame and produces the next decision:

\begin{equation}
(\tilde{s}_{t+1}, c_t, \hat{w}_{t+1}, \hat{a}_{t+1})
\sim \pi_\theta^{+}(\cdot \mid o_{t+1}, s_{t+1}, w_t, a_t, z_t),
\end{equation}
where $\tilde{s}_{t+1}$ describes the current post-failure state, $c_t$ explains why the previous action failed, and $(\hat{w}_{t+1},\hat{a}_{t+1})$ are the corrected reasoning and action for the next environment step. Thus reflection is not a retry on $o_t$: the failed action has already consumed one step and changed the state.

\paragraph{Sample Filtering.} To ensure reliable supervision, we filter samples from both stages jointly by reasoning quality and execution status. We prompt the \rev{fixed pretrained} VLM to parse \rev{the policy's} $w_t$ into JSON and compute the match rate $Q(w_t, s_t) \in [0, 1]$ against the true state, which is thresholded by $\tau$; $z_t$ is taken directly from the environment. Writing $E(w_t)$ for this parsed state and $H(s_t)$ for the corresponding simulator attributes over a predefined set $\mathcal C$, the match rate is $Q(w_t,s_t)=\tfrac{1}{|\mathcal C|}\sum_{c\in\mathcal C}q_c(E(w_t)_c,H(s_t)_c)$, where $q_c\in[0,1]$ uses exact matching for categorical attributes and tolerance-based matching for numeric or spatial ones. We set $\tau=0.7$ for experiments in this work.

With $x_t^{(1)}=o_t$, $y_t^{(1)}=(w_t,a_t)$, $x_{t+1}^{(2)}=(o_{t+1},w_t,a_t,z_t)$ and $y_{t+1}^{(2)}=(\tilde{s}_{t+1},c_t,\hat{w}_{t+1},\hat{a}_{t+1})$:
\begin{equation}
\begin{aligned}
\mathcal{D}_k^{(1)} &= \{\,(x_t^{(1)},y_t^{(1)}) \mid Q(w_t,s_t)\geq\tau,\ z_t=\text{success}\,\},\\
\mathcal{D}_k^{(2)} &= \{\,(x_{t+1}^{(2)},y_{t+1}^{(2)}) \mid z_t=\text{failure},\
Q(\hat{w}_{t+1},s_{t+1})\geq\tau,\ \hat{z}_{t+1}=\text{success}\,\},
\end{aligned}
\end{equation}
and the full dataset is $\mathcal{D}_k = \mathcal{D}_k^{(1)} \cup \mathcal{D}_k^{(2)}$. Both stages instantiate the same grounded-executability filter $\mathcal{G}:=\{Q\geq\tau\ \wedge\ \text{candidate action succeeds}\}$, using $z_t$ in Stage 1 and $\hat z_{t+1}$ in Stage 2; the latter is additionally triggered only when $z_t=\text{failure}$. The Stage-1 instance is precisely the indicator that hardens $\tilde R$ in Eq.~\eqref{eq:proxy_def}. Example samples are shown in Appendix~\ref{app:samples}.

\subsection{Self-Distillation via Projection}
\label{sec:distillation}

We construct the training dataset for each iteration by removing the privileged prompt from the two $(x,y)$ formats above. The supervision in either format is dominated by reasoning and reflection tokens rather than the single action token.

To mitigate catastrophic forgetting and policy oscillation across iterations, we incorporate an experience replay mechanism. At iteration $k$, we construct a replay dataset $\mathcal{D}_{\text{replay}}^{(k)}$ by sampling from previous rollout data with exponential decay. The sampling ratio for data from iteration $j$ ($j < k$) is given by $\rho_j^{(k)} = \alpha \cdot \beta^{k - j - 1}$, where $\alpha \in (0, 1]$ controls the base sampling ratio and $\beta \in (0, 1]$ is the decay factor. The replay dataset is then $\mathcal{D}_{\text{replay}}^{(k)} = \bigcup_{j=0}^{k-1} \text{Sample}(\tilde{\mathcal{D}}_j, \rho_j^{(k)})$, where $\text{Sample}(\cdot, \rho)$ denotes uniform random sampling of a $\rho$-fraction of the dataset. The final training dataset combines the current iteration's projected data with the replay buffer:
$\mathcal{D}_k^{\text{final}} = \tilde{\mathcal{D}}_k \cup \mathcal{D}_{\text{replay}}^{(k)}$, and the policy is updated via supervised fine-tuning (SFT) with the standard negative log-likelihood (NLL) loss over either stage's target sequence $y$ given its non-privileged input $x$:
\begin{equation}
\label{eq:sft_filtered}
\theta' = \arg\min_\theta \mathbb{E}_{(x,y) \sim \mathcal{D}_k^{\text{final}}}
\left[ -\log \pi_\theta(y \mid x) \right].
\end{equation}

\paragraph{A policy-gradient view.} Under mild assumptions, the filtered SFT target in Eq.~\eqref{eq:sft_filtered} is proportional to a binary-reward score-function surrogate of REINFORCE~\citep{williams1992simple} on $\tilde J$ that assigns reward 1 to samples passing the filter $\mathcal{G}$ and 0 otherwise. Hence minimizing the NLL on filtered rollouts improves $\tilde J$, and, under the ordering assumption, also $J$ (derivation in Appendix~\ref{app:pg_view}).

Equivalently, the SFT projects $\pi_\theta^{+}(a \mid o, s)$ onto the space of policies conditioned only on $o$. Let $d^{\pi_\theta^{+}}_{\mathcal{G}}$ be the state-observation visitation distribution of $\pi_\theta^{+}$ conditioned on $\mathcal{G}$; the projection is
\begin{equation}
\pi_{\theta'} = \arg\min_\pi 
\mathbb{E}_{(o,s)\sim d^{\pi_\theta^{+}}_{\mathcal{G}}}
\left[ \mathrm{KL}(\pi_\theta^{+}(\cdot \mid o,s) \;\|\; \pi(\cdot \mid o)) \right],
\end{equation}
so $\pi_{\theta'}$ inherits $\pi_\theta^{+}$'s behavior on $\mathcal{G}$ and $\tilde J(\pi_{\theta'}) \approx \tilde J(\pi_\theta^{+})$; the ordering assumption then carries this over to an expected improvement of $J$. Repeating the improvement--rollout--projection loop can improve $\tilde J$ over successive rounds, although finite data and forgetting may cause fluctuations.

\subsection{Inference}
\label{sec:inference}

At test time, the policy operates solely from visual observations $o_t$ and necessary basic prompts without privileged information. The inference follows a conditional two-stage strategy:

\paragraph{Stage 1: Reasoning and Action.} The model generates $(w_t, a_t) \sim \pi_\theta(\cdot \mid o_t)$ and executes $a_t$.

\begin{rebuttalchange}
\paragraph{Stage 2: Conditional Reflection.} If $a_t$ succeeds (i.e., the environment returns no failure feedback such as colliding with an obstacle, interacting with a non-interactable object, etc.), the agent proceeds directly to the next step of reasoning and action in the resulting state. Upon failure, the model invokes reflection on the resulting frame to produce $(\tilde{s}_{t+1},c_t,\hat{w}_{t+1},\hat{a}_{t+1}) \sim \pi_\theta(\cdot \mid o_{t+1},w_t,a_t,z_t)$, where $\tilde{s}_{t+1}$ describes the post-failure state, $c_t$ is the reflection, and $(\hat{w}_{t+1},\hat{a}_{t+1})$ are the corrected reasoning and action executed as the next step. Reflection is therefore not a retry: the failed action has already consumed a step and moved the environment to $(o_{t+1},s_{t+1})$. This design saves computation on successful actions while enabling recovery from failures.
\end{rebuttalchange}
\section{Experiments}
\label{sec:experiments}

We organize our empirical evaluation around four questions. \textbf{(Q1)} Does STPI improve the reasoning and decision-making quality of VLM agents? \textbf{(Q2)} Is STPI data-efficient compared with action-level supervision and game-reward-driven RL? \textbf{(Q3)} Does STPI distill the VLM's language-token reasoning into vision-conditioned generation, making grounded reasoning reachable from pixels alone? \textbf{(Q4)} How do the key components contribute to training stability and final performance?

\subsection{Environments and Baselines}
\label{sec:environment}

\paragraph{Environments.}
We evaluate our method on three pixel-only games of increasing complexity. In ProcGen-bigfish~\citep{cobbe2020procgen}, the agent must eat 30 smaller fish while avoiding larger ones. MiniHack~\citep{samvelyan2021minihack} is a sandbox of short-horizon NetHack skills; we evaluate on ten tasks spanning crossing, levitation, traps, combat, and maze exploration. Crafter~\citep{matthews2024craftax} is an open-world 2D survival game where the agent must gather, craft, fight, and explore in a procedurally generated world while managing health and hunger. In every game the visual input is the current rendered frame and the policy selects from a game-specific discrete action set; MiniHack additionally provides a short textual action--outcome history. Privileged state is injected only during training rollouts, and evaluation seeds are disjoint from training seeds. Per-game observation and action spaces, evaluation protocols, and metric definitions are given in Appendix~\ref{app:env}.

\begin{rebuttalchange}
\paragraph{Baselines.}
We compare STPI against five baselines spanning two categories. (1) \textit{Zero-shot VLMs}: Qwen3-VL-8B-Instruct~\citep{bai2025qwen3} and Gemini-3.5-flash~\citep{googledeepmind2026gemini35flash}, with the same basic prompt, action space, and failed-action feedback as STPI but without task-specific training. (2) \textit{Trained agents}: SFT, for which rule-based scripts generate action data for ProcGen-bigfish and MiniHack while a PPO-RNN with superhuman performance generates expert state--action pairs on Crafter following~\citet{park2025crafterdojo}; GRPO~\citep{shao2024deepseekmath}, a reinforcement learning baseline using only accumulated game reward; and GiGPO~\citep{feng2025group}, a GRPO variant with step-level game reward. All trained baselines use the same Qwen3-VL-8B-Instruct backbone as STPI. GRPO and GiGPO use the same inference protocol as STPI, including the failed-action feedback of Section~\ref{sec:inference}; SFT omits it because its demonstrations contain no environment outcomes. Implementation details and hyper-parameters are provided in Appendix~\ref{app:impl}.

\rev{\textbf{Checkpoint selection.} SFT uses the final checkpoint after one training epoch. GRPO and GiGPO are evaluated every 10 epochs on eight held-out validation episode seeds, while STPI is evaluated after every self-distillation round on the same validation protocol. For each method, we select the checkpoint with the highest validation reward and report its performance on an independent held-out test set in Table~\ref{tab:main_results}.}
\end{rebuttalchange}

\subsection{Main Results}
\label{sec:main_results}

\begin{table*}[t]
\centering
\begin{rebuttalfloat}
\caption{\textbf{Main results across ProcGen-bigfish, MiniHack, and Crafter}. Shared columns compare zero-shot, SFT, and RL baselines with STPI. The last two columns are STPI with action-token supervision only (\textbf{act.}) and with joint reasoning and action supervision (\textbf{Full}).}
\label{tab:main_results}
\scriptsize
\setlength{\tabcolsep}{0pt}
\begin{tabular*}{\linewidth}{@{\extracolsep{\fill}}llccccccc@{}}
\toprule
\multirow{2}{*}{\textbf{Env.}} & \multirow{2}{*}{\textbf{Metric}} & \multirow{2}{*}{\textbf{Qwen3VL}} & \multirow{2}{*}{\textbf{Gemini-3.5-flash}} & \multirow{2}{*}{\textbf{SFT}} & \multirow{2}{*}{\textbf{GRPO}} & \multirow{2}{*}{\textbf{GiGPO}} & \multicolumn{2}{c}{\textbf{STPI}} \\
\cmidrule(l){8-9}
                               &                                  &                  &                           &                           &                           &                           & \textbf{act.}            & \textbf{Full} \\
\midrule
\multirow{5}{*}{Bigfish}       & Reas.\ Halluc.\ ($\downarrow$)   & 48.3\%           & 51.1\%                    & /                         & 39.8\%                    & 37.3\%                    & /                        & \textbf{14.6\%} \\
                               & Reward ($\uparrow$)              & 0.56\rev{\smallstd{2.31}} & 3.00\rev{\smallstd{4.42}} & 5.41\rev{\smallstd{7.28}} & \rev{7.97\smallstd{10.23}} & \rev{7.31\smallstd{7.93}} & 5.38\rev{\smallstd{9.21}} & \textbf{13.88\rev{\smallstd{18.12}}} \\
                               & Winning Rate ($\uparrow$)        & 0.0\%            & 0.0\%                     & 0.0\%                     & 6.3\%                     & 0.0\%                     & 0.0\%                    & \textbf{31.3\%} \\
                               & Surv.\ Steps ($\uparrow$)        & 82\rev{\smallstd{39}} & 80\rev{\smallstd{66}} & 156\rev{\smallstd{62}} & 144\rev{\smallstd{108}} & 139\rev{\smallstd{87}} & 174\rev{\smallstd{121}} & \textbf{271\rev{\smallstd{108}}} \\
                               & Train Data                       & 0                & 0                         & $\sim$15k                 & $\sim$120k                & $\sim$127k                & $\sim$15k                & $\sim$15k \\
\midrule
\multirow{5}{*}{MiniHack}      & Reas.\ Halluc.\ ($\downarrow$)   & 37.2\%           & \textbf{24.5\%}           & /                         & 34.1\%                    & 36.1\%                    & /                        & 26.2\% \\
                               & Winning Rate ($\uparrow$)        & 13.8\%           & 50.0\%                    & 53.8\%                    & 36.9\%                    & 32.5\%                    & 38.1\%                   & \textbf{58.1\%} \\
                               & Reward ($\uparrow$)              & $-$0.16\rev{\smallstd{0.08}} & 0.41\rev{\smallstd{0.12}} & 0.30\rev{\smallstd{0.20}} & 0.23\rev{\smallstd{0.29}} & 0.22\rev{\smallstd{0.14}} & 0.26\rev{\smallstd{0.21}} & \textbf{0.52\rev{\smallstd{0.18}}} \\
                               & Act.\ Succ.\ ($\uparrow$)        & 68.1\%           & 89.3\%                    & 82.1\%                    & 84.3\%                    & 85.2\%                    & 91.4\%                   & \textbf{94.1\%} \\
                               & Train Data                       & 0                & 0                         & $\sim$18k                 & $\sim$242k                & $\sim$230k                & $\sim$18k                & $\sim$18k \\
\midrule
\multirow{10}{*}{Crafter}      & Reas.\ Halluc.\ ($\downarrow$)   & 49.61\%          & 42.09\%                   & /                         & 41.64\%                   & 42.85\%                   & /                        & \textbf{28.91\%} \\
                               & Act.\ Succ.\ ($\uparrow$)        & 30.48\%          & 33.83\%                   & 46.42\%                   & 46.32\%                   & 49.21\%                   & 48.92\%                  & \textbf{59.80\%} \\
                               & Reward ($\uparrow$)              & 12.1\rev{\smallstd{6.3}} & 14.8\rev{\smallstd{7.2}} & 16.9\rev{\smallstd{7.9}} & 16.3\rev{\smallstd{8.4}} & 20.5\rev{\smallstd{8.2}} & 15.2\rev{\smallstd{5.9}} & \textbf{27.9\rev{\smallstd{9.3}}} \\
                               & Achiev.\ ($\uparrow$)            & 3.3\rev{\smallstd{1.9}} & 3.9\rev{\smallstd{3.1}} & 2.2\rev{\smallstd{1.8}} & 4.2\rev{\smallstd{2.9}} & 4.9\rev{\smallstd{4.1}} & 2.0\rev{\smallstd{2.5}} & \textbf{7.5\rev{\smallstd{4.2}}} \\
                               & Surv.\ Steps ($\uparrow$)        & 122\rev{\smallstd{77}} & 103\rev{\smallstd{86}} & 158\rev{\smallstd{84}} & 142\rev{\smallstd{99}} & 149\rev{\smallstd{70}} & 143\rev{\smallstd{119}} & \textbf{171\rev{\smallstd{92}}} \\
                               & Best Material                    & wood             & stone                     & stone                     & stone                     & stone                     & stone                    & \textbf{coal} \\
                               & Best Tool                        & wood pickaxe     & wood pickaxe              & wood pickaxe              & wood pickaxe              & wood pickaxe              & wood pickaxe             & \textbf{stone pickaxe} \\
                               & Best Weapon                      & /                & /                         & /                         & /                         & /                         & /                        & \textbf{wood sword} \\
                               & Best Defeated Crt.               & zombie           & cow                       & zombie                    & cow                       & zombie                    & zombie                   & \textbf{skeleton} \\
                               & Train Data                       & 0                & 0                         & $\sim$100k                & $\sim$144k                & $\sim$150k                & $\sim$30k                & $\sim$30k \\
\bottomrule
\end{tabular*}
\end{rebuttalfloat}
\vspace{-1.0em}
\end{table*}

\begin{figure*}[t]
\centering
\includegraphics[width=0.95\textwidth]{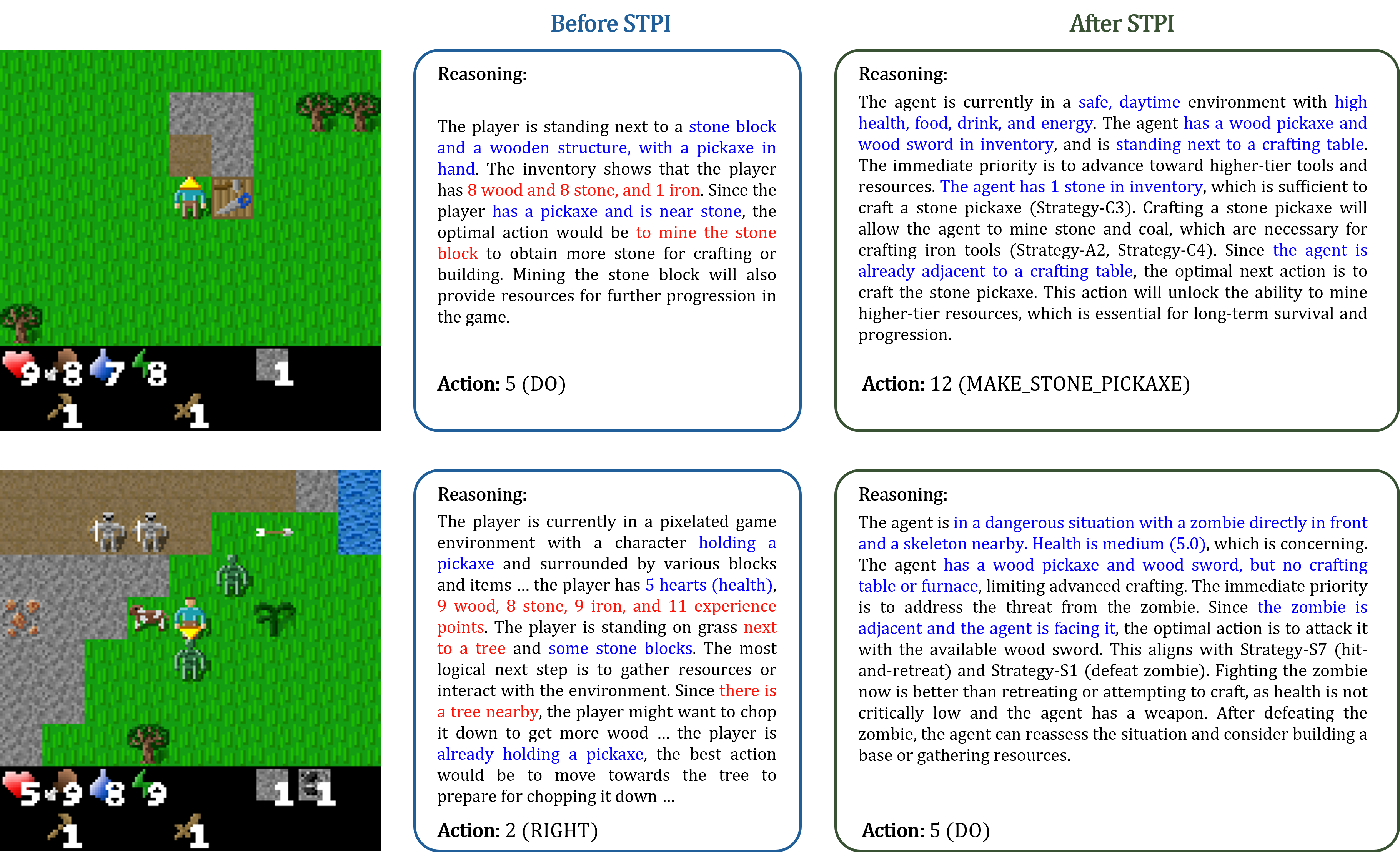}
\vspace{-0.6em}
\caption{\textbf{Reasoning examples before and after STPI training on identical observations.} Each row shows one Crafter state (left) together with the pixel-only reasoning and action produced by Qwen3-VL-8B-Ins before (middle) and after STPI (right). Blue text marks reasoning content that is consistent with the true state, while red text marks hallucinations.}
\label{fig:reasoning_case}
\vspace{-1.0em}
\end{figure*}

\begin{figure*}[t]
\centering
\begin{rebuttalfloat}
\centering
\includegraphics[width=0.85\linewidth]{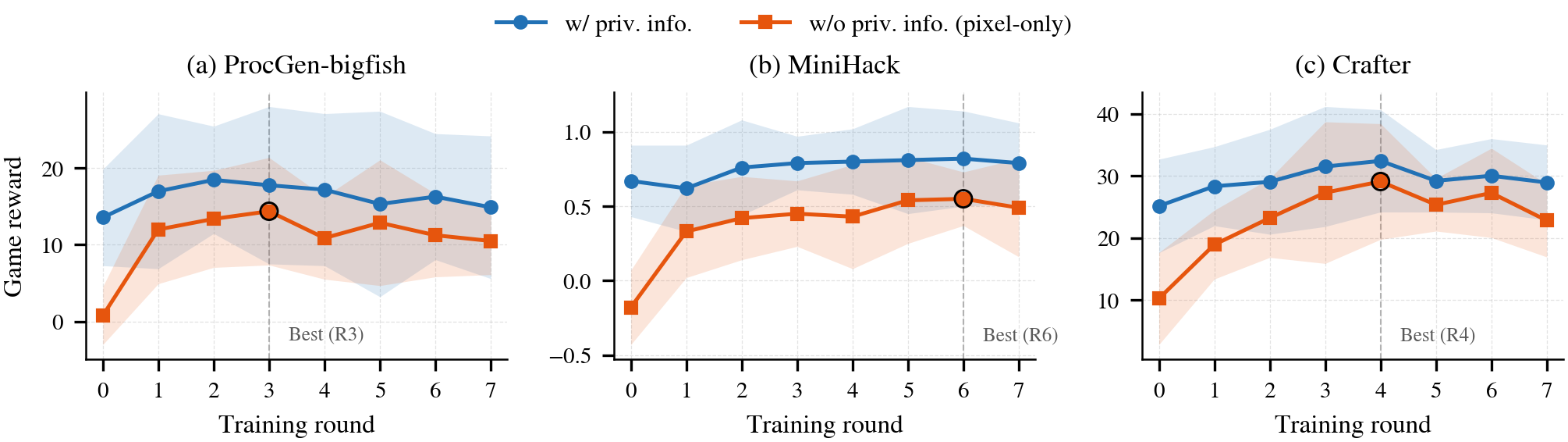}
\caption{\textbf{Average \rev{validation} reward ($\pm$1 std.) across training rounds for full STPI.} \rev{Each point is evaluated on eight held-out validation episode seeds.} Panels follow increasing complexity: (a)~ProcGen-bigfish, (b)~MiniHack, (c)~Crafter. Blue: evaluation with privileged information; orange-red: pixel-only evaluation. The circled point marks the round with the highest pixel-only \rev{validation} reward.}
\label{fig:reward_curves}
\end{rebuttalfloat}
\end{figure*}

\begin{rebuttalchange}
Table~\ref{tab:main_results} compares STPI with all baselines; we draw three observations.

\textbf{STPI improves both game play and reasoning.} Full STPI attains the highest reward and game progress on all three games: it is the only method that wins bigfish episodes consistently ($31.3\%$ vs.\ at most $6.3\%$), achieves the highest winning rate and action success on MiniHack, and on Crafter unlocks the most achievements while being the only agent that mines coal, crafts a stone pickaxe and a wood sword, and defeats skeletons. These gains come with lower reasoning hallucination than every trained baseline sharing the same backbone (e.g., $14.6\%$ vs.\ $37.3\%$ on bigfish and $28.9\%$ vs.\ $41.6\%$ on Crafter).

\textbf{Reasoning bridges pixels and game play.} The \textbf{act.} variant distills the same privileged rollouts but supervises only the action tokens. Without reasoning, the gain largely vanishes: action-only STPI performs on par with SFT on bigfish and Crafter (reward $5.38$ vs.\ $5.41$ and $15.2$ vs.\ $16.9$) and never wins a bigfish episode, while on MiniHack it reaches high action success ($91.4\%$) yet a winning rate $20$ points below Full, producing locally valid moves without goal-directed behavior. Privileged action labels alone therefore do not transfer to a pixel-only policy; it is the reasoning trace, which verbalizes what the frame shows and why an action follows, that allows the policy to recover privileged-quality decisions from pixels.

\rev{\textbf{STPI is data-efficient.} STPI consumes 15k--30k retained samples during optimization, substantially fewer than the RL baselines, while still outperforming both on every game. Appendix Table~\ref{tab:end_to_end_cost} provides a separate end-to-end cost comparison that accounts for all stages of training. We attribute this efficiency to dense supervision on reasoning tokens, which carries more learning signal per sample than action tokens or sparse rewards.}
\end{rebuttalchange}

Figure~\ref{fig:reasoning_case} illustrates this mechanism on Crafter: the pre-trained model, while occasionally correct, often misperceives the player's state, nearby objects, and their interaction affordances, and disregards the game's survival logic. For instance, it may decide to move right to chop a tree despite an immediate threat. After STPI, the model grounds its reasoning much more reliably in the actual game state and acts consistently with the underlying game logic. Despite these improvements, game agents relying solely on visual input still fall short of human performance: for reference, PPO-RNN reaches 20 achievements on average and human players 18.8~\citep{hafner2021benchmarking}.

\begin{rebuttalchange}
Figure~\ref{fig:reward_curves} further shows how these gains emerge over training. In all three games, the policy evaluated with privileged information outperforms its pixel-only counterpart at every round, supporting the implicit policy improvement assumption of Section~\ref{sec:state_grounding}. Meanwhile, the pixel-only reward rises steadily in early rounds and the gap to the privileged policy narrows, indicating that each round distills privileged-quality behavior into the pixel-only policy. Performance may decline mildly after the peak due to forgetting and training instability, which we mitigate by experience replay and checkpoint selection on held-out scenarios.
\end{rebuttalchange}

\subsection{Distilling Reasoning into Vision-Conditioned Generation}
\label{sec:reasoning_probe}

A central claim of STPI is that reasoning supervision transfers the VLM's \emph{language-token} reasoning ability onto \emph{vision-conditioned} outputs, so that the pixel-only policy behaves as if it had access to privileged information. We study this mechanism at the token level through a Crafter case study.

\noindent
\begin{minipage}[t]{0.56\linewidth}
On 100 randomly selected testing states from Crafter, we first sample a reference reasoning trace $R^{\star}$ from the pre-STPI model with the pixel\,+\,privileged prompt, which reflects the grounded reasoning the VLM can already produce when privileged facts are given in the language prompt. We then score this \emph{same} $R^{\star}$ as the target span under both the pre- and post-STPI models fed with a pixel-only prompt (teacher-forced, one forward pass), and report, averaged over $R^{\star}$, the per-token negative log-likelihood $\mathrm{NLL}(R^{\star}\mid o_t){=}{-}\tfrac{1}{|R^{\star}|}\sum_{k}\log p_{\theta}(r_k\mid o_t, r_{<k})$ and its perplexity $\mathrm{PPL}{=}\exp(\mathrm{NLL})$. Lower NLL / PPL means the model assigns higher probability to the grounded trace, so $\Delta{=}\mathrm{Post}{-}\mathrm{Pre}$ quantifies how much easier the grounded reasoning becomes for the pixel-only model after STPI.
\end{minipage}\hfill
\begin{minipage}[t]{0.42\linewidth}
\centering
\captionof{table}{\textbf{Token-level NLL/PPL of a privileged reference $R^{\star}$ from pixels.} \textbf{Pre}/\textbf{Post}: before/after STPI. \textbf{Ref.$^{\dagger}$}: privileged-prompt upper bound (not comparable). $\Delta=$ Post $-$ Pre (lower is better).}
\label{tab:teacher_nll}
\scriptsize
\setlength{\tabcolsep}{2.5pt}
\begin{tabular}{lcccc}
\toprule
\textbf{Metric} & \textbf{Pre} & \textbf{Post} & \textbf{Ref.$^{\dagger}$} & \textbf{$\Delta$} \\
\midrule
mean NLL $\downarrow$   & 1.363 & \textbf{1.272} & 0.381 & $-0.091$ \\
median NLL $\downarrow$ & 1.366 & \textbf{1.271} & 0.381 & $-0.095$ \\
mean PPL $\downarrow$   & 4.02  & \textbf{3.66}  & 1.47  & $-0.36$ \\
median PPL $\downarrow$ & 3.92  & \textbf{3.56}  & 1.46  & $-0.36$ \\
\midrule
\multicolumn{5}{l}{PPL ratio (Post\,/\,Pre, median): \textbf{0.91}} \\
\bottomrule
\end{tabular}
\end{minipage}

Table~\ref{tab:teacher_nll} shows that STPI uniformly lowers the cost of generating the grounded trace $R^{\star}$ from pixels alone ($\Delta\mathrm{NLL}{=}{-}0.095$, median $\mathrm{PPL}$ ratio $0.91$) across all four aggregates. Since both models see the same pixels and target, the drop directly measures how much more naturally the post-STPI model produces grounded reasoning that was previously reachable only with privileged inputs, providing token-level evidence that STPI routes the VLM's language-token reasoning ability into vision-conditioned generation---the mechanism behind the behavior-level gains in Table~\ref{tab:main_results}.

\subsection{Ablation Analysis}
\label{sec:ablation_analysis}

\begin{rebuttalchange}
We ablate four components of STPI: reflection, state grounding, reasoning filtering, and experience replay. Table~\ref{tab:ablation_delta} reports the change of each variant relative to full STPI.
\end{rebuttalchange}

\begin{table*}[t]
\centering
\vspace{-0.6em}
\begin{rebuttalfloat}
\caption{\textbf{Ablation study on STPI components.} $\Delta$ is the change relative to full STPI in Table~\ref{tab:main_results}. \textit{Progress} is winning rate for bigfish and MiniHack, and achievement count for Crafter.}
\label{tab:ablation_delta}
\fontsize{7.5}{8.5}\selectfont
\setlength{\tabcolsep}{0pt}
\begin{tabular*}{\linewidth}{@{\extracolsep{\fill}}llccccc@{}}
\toprule
\textbf{Env.}             & \textbf{Variant}    & $\Delta$ Reward $\uparrow$ & $\Delta$ Halluc. $\downarrow$ & $\Delta$ Act. Succ. $\uparrow$ & $\Delta$ Progress $\uparrow$ & $\Delta$ Surv. Steps $\uparrow$ \\
\midrule
\multirow{4}{*}{Bigfish}  & w/o Reflection      & $-$0.3                     & $-$2.6\%                      & /                              & $+$0.0\%                     & $-$4.8 \\
                          & w/o State-Grounding & $-$5.9                     & $+$12.4\%                     & /                              & $-$25.0\%                    & $-$72.0 \\
                          & w/o Filtering       & $-$0.9                     & $+$4.3\%                      & /                              & $+$0.0\%                     & $+$14.0 \\
                          & w/o Replay          & $-$1.5                     & $+$3.9\%                      & /                              & $-$12.5\%                    & $-$32.0 \\
\midrule
\multirow{4}{*}{MiniHack} & w/o Reflection      & $-$0.04                    & $-$1.9\%                      & $-$2.7\%                       & $-$4.3\%                     & / \\
                          & w/o State-Grounding & $-$0.23                    & $+$9.9\%                      & $-$6.8\%                       & $-$18.1\%                    & / \\
                          & w/o Filtering       & $-$0.10                    & $+$6.5\%                      & $-$4.2\%                       & $-$5.6\%                     & / \\
                          & w/o Replay          & $-$0.10                    & $+$4.8\%                      & $-$2.7\%                       & $-$5.6\%                     & / \\
\midrule
\multirow{4}{*}{Crafter}  & w/o Reflection      & $-$6.8                     & $+$5.0\%                      & $-$8.4\%                       & $-$2.5                       & $-$3.0 \\
                          & w/o State-Grounding & $-$10.9                    & $+$29.4\%                     & $-$15.0\%                      & $-$3.6                       & $-$38.0 \\
                          & w/o Filtering       & $-$2.6                     & $+$4.2\%                      & $-$2.0\%                       & $-$0.4                       & $-$3.0 \\
                          & w/o Replay          & $-$4.0                     & $-$1.6\%                      & $-$5.1\%                       & $-$0.7                       & $+$12.0 \\
\bottomrule
\end{tabular*}
\end{rebuttalfloat}
\vspace{-1.0em}
\end{table*}

\begin{rebuttalchange}
Removing any component lowers reward in all three games, but the magnitude differs markedly. State grounding matters most: without privileged state in the rollouts, the augmented policy is no better than the policy being trained, implicit policy improvement vanishes, and this variant suffers the largest drops in reward and game progress together with the largest rise in hallucination. Reflection enables recovery from failed actions, and removing it in both training and inference lowers performance. Reasoning filtering keeps poorly grounded traces out of the distillation data, and dropping it raises hallucination in every game. Experience replay (Section~\ref{sec:distillation}) counteracts forgetting across iterations, and removing it reduces reward and game progress.
\end{rebuttalchange}

\begin{revision}
The \emph{w/o State-Grounding} variant is closely related to a game-domain adaptation of STaR~\citep{zelikman2022star} and iterative rejection-sampling fine-tuning (RFT)~\citep{yuan2023scaling}: the current policy generates candidate reasoning--action traces without privileged-state hints, and the grounding-quality filter retains accepted traces for the next SFT round. The correspondence is not exact because open-ended game actions lack a unique answer verifier; STPI therefore uses state-grounding quality and action executability instead of final-answer correctness. Its substantial degradation in Table~\ref{tab:ablation_delta} shows that iterative self-training alone cannot reliably bootstrap a visually hallucinating policy without privileged grounding.
\end{revision}
\section{Conclusion and Discussion}
\label{sec:conclusion_discussion}

\begin{rebuttalchange}
In this work, we presented STPI, a self-taught policy improvement framework that addresses the mismatch between QA-centric VLM pretraining and pixel-only game play by turning the VLM's language-token reasoning into the alignment target for post-training. STPI iteratively alternates between privileged state-grounded rollouts that produce high-quality reasoning and reflection traces, and self-distillation that projects these traces back into a pixel-only policy \rev{using self-generated supervision rather than expert demonstrations}. Across three pixel-only games of increasing complexity, ProcGen-bigfish, MiniHack, and Crafter, STPI outperforms zero-shot, SFT, and RL baselines on game metrics with substantially fewer samples, shows an overall reduction in reasoning hallucination, improves action success, and yields interpretable reasoning traces. Supervising actions alone on the same privileged rollouts recovers little of this gain, confirming that reasoning is what bridges visual observations and game play.

Several limitations still remain. First, STPI relies on privileged state information during training, which is available in simulators but may be hard to obtain in real-world tasks. Second, with single-frame visual observations the agent still falls short of human-level performance on long-horizon pixel-only game play. Third, policies are trained per game and do not yet transfer to unseen games, and iterative self-distillation can suffer mild forgetting in later rounds. These point to future directions: replacing privileged state with latent or world-model states, conditioning on visual histories with hierarchical planning, multi-game co-training with more stable iterative updates, and integrating STPI with RL by rewarding the reasoning process itself.
\end{rebuttalchange}

\bibliography{main}
\bibliographystyle{iclr2027_conference}

\appendix
\section{Supplementary Material}
\label{sec:supplementary}

This supplementary material provides implementation-level details that are omitted from the main text. Appendix~\ref{app:samples} gives full prompt templates and output examples used in the two-stage state-grounded rollout, together with the JSON format of the final SFT training samples. Appendix~\ref{app:pg_view} first justifies the grounded-executability proxy $\tilde J$ introduced in Section~\ref{sec:overview} by expanding its three monotonicity intuitions (L1)--(L3), and then develops the \emph{policy-gradient view} of STPI, showing in detail why the filtered SFT objective is, up to a positive scaling, a REINFORCE-style estimator of $\nabla \tilde J$. Appendix~\ref{app:env} documents the three environments we use, including their observation and action spaces, evaluation protocols, and metric definitions. Appendix~\ref{app:impl} summarizes the training and inference hyper-parameters of all baselines and of STPI itself.

\subsection{Prompt Templates and Sample Formats}
\label{app:samples}

We describe the data constructed by the state-grounded rollout and consumed by the self-distillation SFT. A successful Stage-1 action may yield a sample $(o_t,w_t,a_t)$. If that action fails, it first advances the environment to $(o_{t+1},s_{t+1})$ and then triggers Stage 2 on the resulting frame; a successful correction may yield a sample with input $(o_{t+1},w_t,a_t,z_t)$ and target $(\tilde s_{t+1},c_t,\hat w_{t+1},\hat a_{t+1})$. Both stages are converted into the same SFT JSON schema before training. We first show the Stage-1 prompt/output pair, then the Stage-2 pair, and finally the SFT dataset record, all for Crafter. Bigfish and MiniHack follow the same conditional two-stage structure; we list their prompts at the end of this section and show only the parts that differ.

\paragraph{Stage-1 prompt (reasoning and action).}
The Stage-1 prompt concatenates a role description, the observation specification, the 17-action space, a structured list of strategies identified by \texttt{Strategy-XN} codes, and the required output format. A condensed version is shown below (the full strategy list follows \texttt{Strategy-A1..A4}, \texttt{F1..F5}, \texttt{S1..S7}, \texttt{D0}, \texttt{M1..M12}, \texttt{P1..P4}, \texttt{C0..C7}, \texttt{R1}, \texttt{O1..O7}):

{\footnotesize
\begin{verbatim}
[image: game screenshot o_t]  +  [privileged state s_t appended as text, Stage-1 only]

You are a Crafter action decision assistant.
You control an agent in a top-down 2D world. You observe the world via an
image showing your local surroundings and inventory. You must maintain
health, food, water, and rest; episodes end on death or after 10,000 steps.

Action Space (output the integer code):
 0: NOOP   1: LEFT   2: RIGHT   3: UP   4: DOWN
 5: DO     6: SLEEP  7: PLACE_STONE    8: PLACE_TABLE   9: PLACE_FURNACE
10: PLACE_PLANT       11: MAKE_WOOD_PICKAXE   12: MAKE_STONE_PICKAXE
13: MAKE_IRON_PICKAXE 14: MAKE_WOOD_SWORD     15: MAKE_STONE_SWORD
16: MAKE_IRON_SWORD

Basic strategies:
### Achievement dependency
(Strategy-A1) Wood path: Collect Wood -> Place Table -> Make Wood Pickaxe / Sword.
(Strategy-A2) Stone path: Collect Stone -> Place Stone -> Make Stone Pickaxe / Sword.
(Strategy-A3) Smelting and iron path: Place Furnace -> Collect Coal/Iron ->
              smelt iron -> Make Iron Pickaxe / Sword.
(Strategy-A4) Collect Diamond requires Iron Pickaxe.

### Food / drink / energy
(Strategy-F1) Eat Cow.   (Strategy-F2) Collect Sapling -> Place Plant -> Eat Plant.
(Strategy-F3) Collect Drink.   (Strategy-F4) Sleep restores energy.
(Strategy-F5) Wake Up after safe sleep.

### Combat and safety
(Strategy-S1) Defeat Zombie / Skeleton when necessary.
(Strategy-S2) Weapon priority: Iron > Stone > Wood > Bare hands.
(Strategy-S3) Retreat if health is low. (Strategy-S4) Avoid multi-enemy fights.
(Strategy-S5) Seek cover against ranged foes. (Strategy-S6) Hit-and-retreat.
(Strategy-S7) Engage if health is adequate and an enemy is near.

### DO
(Strategy-D0) Must face and be adjacent to the target; otherwise DO fails.

### Collecting materials
(Strategy-M1..M12) wood / stone / coal / iron / diamond / table / furnace /
drink / sapling / plant / wheat / meat, each with its required tool or action.

### Crafting and placement
(Strategy-P1..P4) Place Table (2 wood) / Furnace (1 stone) / Stone (1 stone) /
                  Plant (1 sapling, on grass).
(Strategy-C0) Wood/stone tools need a table nearby.
(Strategy-C1) Iron tools need both a table and a furnace.
(Strategy-C2..C7) wood/stone/iron pickaxe and sword recipes.

### Reflection
(Strategy-R1) If your last action failed, try a DIFFERENT action this time.

### Others
(Strategy-O1..O7) base-building, earliest unmet prerequisite, tier progress,
smelting prerequisites, food/drink stability, decision checklist, and
default behavior when no immediate danger.

[Privileged state appended during training only]
True state s_t = { player: {pos, health, food, drink, energy, direction, ...},
                   inventory: {...}, nearby entities: [...],
                   affordances: {can_make_wood_pickaxe, can_sleep, ...} }

Output format:
- <explanation>explanation for why this action is optimal</explanation>
- <action>action_id (ACTION_NAME)</action>
- Do not output any extra text.
\end{verbatim}
}

\paragraph{Stage-1 model output (example).}
The model emits one \texttt{<explanation>} span followed by one \texttt{<action>} span; the former is the reasoning trace $w_t$ and the latter carries the action $a_t$:

{\footnotesize
\begin{verbatim}
<explanation>                                     # = w_t
The agent has 2 wood in inventory but no crafting table. Strategy-O2 says to
prioritize the earliest unmet prerequisite that unlocks further crafting, so
placing a table is the best next step. There is no immediate threat (health
8/8, no adjacent enemy), and the agent is standing on grass, satisfying the
placement condition (Strategy-P1). Placing the table enables Make Wood
Pickaxe next, which starts the Stone path (Strategy-A2).
</explanation>
<action>8 (PLACE_TABLE)</action>                # = a_t
\end{verbatim}
}

\paragraph{Stage-2 prompt (reflection and correction).}
Stage 2 is invoked only after the Stage-1 action fails. Because the failed action has already consumed a step, the prompt uses the resulting frame $o_{t+1}$ together with the previous \texttt{<explanation>}/\texttt{<action>} span and failure marker, and asks the model for four structured fields. The template is:

{\footnotesize
\begin{verbatim}
[image: resulting screenshot o_{t+1}]  +  [privileged s_{t+1} appended, Stage-2 only]

You are a Crafter action decision assistant performing self-reflection and
improvement. A Stage-1 model has already produced:

<explanation>{w_t from Stage-1}</explanation>
<action>{a_t from Stage-1}</action>

**Important: The above action FAILED when executed in the game.**

The failed action has already advanced the environment to the CURRENT image.
Given this resulting image and the Stage-1 output above, perform:
1. Describe the current post-failure state.
   Wrap in <outcome>...</outcome>.                    # = state description s~_{t+1}
2. Reflect on the Stage-1 reasoning: evaluate its accuracy and identify any
   issues. Wrap in <reflection>...</reflection>.      # = c_t
3. Produce the reasoning for the NEXT action based on your reflection.
   Wrap in <reasoning>...</reasoning>.                # = hat{w}_{t+1}
4. Output the next action consistent with the improved reasoning.
   Wrap in <action>action_id (ACTION_NAME)</action>.  # = hat{a}_{t+1}
\end{verbatim}
}

\paragraph{Stage-2 model output (example).}
Below is a representative output, with the mapping to $(\tilde s_{t+1},c_t,\hat w_{t+1},\hat a_{t+1})$ marked inline:

{\footnotesize
\begin{verbatim}
<outcome>                                       # = s~_{t+1}
The action MAKE_STONE_SWORD failed: the agent already has a stone sword
(inventory.stone_sword = 1) and can_make_stone_sword is false. Inventory and
map are unchanged; however health dropped from 8 to 6, indicating the zombie
in front continued to deal damage while the crafting attempt was rejected.
</outcome>
<reflection>                                    # = c_t
The Stage-1 reasoning ignored the affordance can_make_stone_sword = false
and the fact that a stone sword was already in inventory, so the chosen
crafting action was infeasible. The more urgent issue (an adjacent zombie
with health dropping) was not addressed.
</reflection>
<reasoning>                                     # = hat{w}_{t+1}
A zombie is directly in front and adjacent (Strategy-D0 satisfied), and the
agent already holds a stone sword (Strategy-S2). With health still 6
(adequate by Strategy-S7), engaging the zombie with DO is the correct choice:
it clears the immediate threat and avoids further health loss, whereas any
movement or crafting in this tile would waste a step under attack.
</reasoning>
<action>5 (DO)</action>                         # = hat{a}_{t+1}
\end{verbatim}
}

\paragraph{SFT training sample format.}
After removing the privileged prompt, both Stage-1 and Stage-2 rollouts are serialized into the same JSON schema: a \texttt{conversations} list with a single human/gpt turn and an \texttt{images} list. During projection the supervision token span consists of the whole \texttt{gpt} turn (reasoning plus action for Stage-1; outcome, reflection, reasoning and action for Stage-2), which makes reasoning tokens dominate the loss.

A Stage-1 sample:
{\footnotesize
\begin{verbatim}
{
  "conversations": [
    {"from": "human", "value": "<image>\nYou are a Crafter action decision
        assistant.\n You receive the current observation image.\n
        Output the optimal next action for the current state.\n
        The action must be consistent with the explanation.\n
        Action space:[17-action space]...\n
        Output format requirement:\n
        - First output one explanation block: 
        <explanation>reasoning for why this action is optimal</explanation>\n
        - Then output one action block: <action>action_id (ACTION_NAME)</action>\n
        - Do not output any extra text."},
    {"from": "gpt",   "value": "<explanation>The agent has 2 wood in inventory
        but no crafting table ... Placing the table enables Make Wood
        Pickaxe next.</explanation>\n<action>8 (PLACE_TABLE)</action>"}
  ],
  "images": [".../episode_00010_step_00233.png"]
}
\end{verbatim}
}

A Stage-2 sample:
{\footnotesize
\begin{verbatim}
{
  "conversations": [
{"from": "human", "value": "<image>\nYou are a Crafter action decision
        assistant performing self-reflection and improvement.\n
        A stage-1 model analyzed the previous observation image
        and produced the following output:\n\n<explanation>...</explanation>\n
        <action>15 (MAKE_STONE_SWORD)</action>\n\n**Important: The above action
        FAILED and the displayed image is the resulting new frame.**\n\nNow ...
        1. <outcome>...</outcome>
        2. <reflection>...</reflection>  3. <reasoning>...</reasoning>
        4. <action>action_id (ACTION_NAME)</action>."},
    {"from": "gpt",   "value": "<outcome>The action MAKE_STONE_SWORD failed
        ...</outcome>\n<reflection>The stage-1 reasoning ignored the
        affordance ...</reflection>\n<reasoning>A zombie is directly in
        front ...</reasoning>\n<action>5 (DO)</action>"}
  ],
  "images": [".../episode_09321_step_00270.png"]
}
\end{verbatim}
}

\paragraph{ProcGen-bigfish prompt templates.}
Bigfish follows the same two-stage schema with a compact JSON output instead of tagged blocks. The Stage-1 pixel-only prompt is shown below in condensed form; the privileged prompt is identical except that it also documents the ground-truth block appended to the user turn.

{\footnotesize
\begin{verbatim}
[image: game frame o_t]  +  [privileged block appended as text, training rollouts only]

You play Procgen `bigfish` (top-down 2D underwater) from the RGB frame ONLY.
Identify everything by COLOR, SHAPE and RELATIVE SIZE. EAT fish strictly
SMALLER than yours (+1; +10 for 30 eaten). Touching a LARGER fish ends the
episode (0 reward).

## Identifying YOUR fish
YOUR fish is ALWAYS the GREEN clownfish -- it is the ONLY green fish on
screen. A fish is "smaller" only if its bounding box is visibly (>=10%)
smaller than yours; treat ties as NOT edible.

## Actions
  0 UP     3 RIGHT    6 UP_RIGHT
  1 DOWN   4 NOOP     7 DOWN_LEFT
  2 LEFT   5 UP_LEFT  8 DOWN_RIGHT

## Threat tier for the NEAREST LARGER fish
IMMINENT   : same row/column band OR sprites almost touching.
CAUTIONARY : diagonal quadrant, roughly 3-7 body-lengths away.
NEGLIGIBLE : diagonal AND >~7 body-lengths away, or no larger fish.

## Priority (stop at first match)
  1. LARGER IMMINENT -> move in the direction that opens the gap fastest.
  2. Smaller fish visible -> move TOWARD the closest one.
  3. No smaller fish visible -> move toward the SCREEN CENTER.

## Output -- STRICT
ONE LINE of compact JSON, no markdown:
  {"reason": "<...>", "action": <int 0-8>}
\end{verbatim}
}

The Stage-2 suffix used after a failed action:

{\footnotesize
\begin{verbatim}
The previous action already executed and FAILED (<reason>). The environment
has moved to a NEW frame.
Previous reason: <w_t>
Previous action: <a_t>
Describe the current state, write a brief reflection, then a new reason
and action.
ONE LINE JSON: {"outcome":"<...>", "reflection":"<...>", "reason":"<...>",
                "action": <int 0-8>}
\end{verbatim}
}

\paragraph{MiniHack prompt templates.}
MiniHack reuses the tagged output format of Crafter. Because its action set is task-dependent, the available actions are listed in the prompt at every step, and the shared rules are followed by one family-specific strategy block selected by task type (\texttt{Z1..Z3} for mazes, \texttt{H1..H3} for hazards, \texttt{B1..B3} for horde battles, \texttt{K1} for dark rooms, \texttt{U1..U3} for item use).

{\footnotesize
\begin{verbatim}
[image: 9x9 tile crop o_t]  +  [state description appended, training rollouts only]

You are playing MiniHack (a NetHack dungeon task). The image is a top-down
tile view of the dungeon centred on your character. Black areas are
unexplored or out of sight. You may see stone walls, room floor, corridors,
doors, a staircase down, items and monsters.

Rules of movement and interaction:
- Compass moves (N/S/E/W and diagonals) move one tile. Moving into a monster
  ATTACKS it. Moving into a wall wastes the turn.
- Diagonal moves are ILLEGAL inside corridors and through doorways.
- Walking into a closed door OPENS it. Where the action list offers them:
  PICKUP, OPEN, KICK, EAT / WEAR / QUAFF / ZAP use inventory items. Only ever
  choose actions that appear in the available-actions list.
- You die at 0 HP; the episode also ends when the task is complete (often by
  reaching the staircase DOWN).

Basic strategies:
(Strategy-G1) If the goal is visible, move toward it.
(Strategy-G2) Otherwise explore unexplored dark areas systematically.
(Strategy-G3) Black tiles are UNEXPLORED, not walls.
(Strategy-G4) Do not bounce back and forth between the same tiles.
(Strategy-C1) Attack adjacent monsters only when your HP is comfortable.
(Strategy-C2) NEVER step into lava; cross hazards only while levitating.
(Strategy-D1) Closed door in the way: walk into it to open it.
(Strategy-I1) Stand on an item, then PICKUP; use task items when required.
(Strategy-R1) If your last action failed, do NOT repeat it.
(Strategy-O1) Checklist: adjacent threat? -> goal visible? -> nearest
              unexplored direction? -> then act.
[+ one family block, e.g. (Strategy-U1..U3) for item-use tasks]

Task: <task hint>
Available actions (pick exactly one): N, E, S, W, NE, SE, SW, NW, PICKUP, ...

Reply ONLY with this exact format:
<reasoning>your brief reasoning in 1-3 sentences</reasoning>
<action>ACTION_NAME</action>
\end{verbatim}
}

The user turn carries the five-step action history and, in privileged rollouts, a natural-language rendering of the engine state. The privileged system prompt adds the two paragraphs below; the second keeps the teacher's reasoning phrased as a player would phrase it, so that the distilled traces remain reachable from pixels.

{\footnotesize
\begin{verbatim}
Recent actions (most recent first):
- 1 step ago: E (failed) [blocked_by_wall]
- 2 step ago: SE (ok)
...
Look at the current view and decide your next action.

[privileged only] In addition to the image, you receive a state JSON
describing the current dungeon view, your vitals, inventory and the last
game message. Use both to choose the best action.

[privileged only] STRICT REASONING CONSTRAINT: your <reasoning> text MUST
describe what you see in plain natural language. Do NOT mention any JSON
field name, do NOT quote raw numeric values from the state JSON. Refer to
objects the way a human player would (e.g. 'the staircase to my south-east').
\end{verbatim}
}

The Stage-2 prompt used after a failed action keeps the same system prompt and action list, shows the resulting frame, and replaces the reply format:

{\footnotesize
\begin{verbatim}
[image: resulting 9x9 tile crop o_{t+1}]  +  [state description, training only]

Your previous action FAILED and the game has moved to the CURRENT view.
Previous reasoning: <w_t>
Previous action: <a_t> (failed) [<failure reason>]

Reply ONLY with this exact format:
<outcome>what the current view shows after the failure</outcome>
<reflection>why the previous action failed</reflection>
<reasoning>your brief reasoning for the next action</reasoning>
<action>ACTION_NAME</action>
\end{verbatim}
}

\subsection{Justifying the Proxy and Policy-Gradient View of STPI}
\label{app:pg_view}

This appendix justifies two claims from the main text: (i) $\tilde J$ in Eq.~\eqref{eq:proxy_def} is a reasonable \emph{working surrogate} for $J$, and (ii) under mild simplifying assumptions, the filtered SFT objective of STPI is proportional to a one-step, binary-reward REINFORCE surrogate on $\tilde J$. We use the language of \emph{surrogate} and \emph{heuristic justification} throughout; a fully rigorous POMDP-level derivation is beyond our scope.

\paragraph{A.2.1~Why $\tilde J$ is a reasonable proxy for $J$.}
Recall $\tilde R_t = \lambda_1\, Q(w_t, s_t) + \lambda_2\, \mathbf 1[z_t = \text{success}]$ and $\tilde J(\pi) = \mathbb E_{\tau \sim \pi}[\sum_t \tilde R_t]$. Three monotonicity intuitions link $\tilde J$ back to $J(\pi) = \mathbb E_{\tau \sim \pi}[\sum_t \gamma^t R(s_t, a_t)]$:
\begin{itemize}
  \item \textbf{(L1) Better reasoning $\Rightarrow$ better actions.} Since $a$ is emitted after $w$ is written, a more faithful $w$ (higher $Q$) concentrates $\pi(a\mid o, w)$ on state-consistent actions, so $\mathbb E[R(s,a)\mid o,w]$ is non-decreasing in $Q(w,s)$.
  \item \textbf{(L2) Feasibility is near-necessary for reward.} In Crafter (Appendix~\ref{app:env}), positive per-step reward is almost always paid by an achievement unlock, and every unlock requires $z_t=\text{success}$. Hence $\mathbb E[R_t] \le \rho_{\mathrm{surv}} + \kappa_h\mathbb E[|h_t - h_{t-1}|] + C\,\Pr[z_t=\text{success}]$.
  \item \textbf{(L3) Dense decomposition mitigates credit assignment.} Unlike sparse $R$, both $Q$ and $\mathbf 1[z=\text{success}]$ are per-step observables, giving a lower-variance signal that makes NLL-style learning on $\tilde R$ numerically well-behaved.
\end{itemize}

\emph{Ordering preservation as a working assumption.}
(L1)--(L3) do \emph{not} rigorously imply $\tilde J(\pi_1) \ge \tilde J(\pi_2) \Rightarrow J(\pi_1) \gtrsim J(\pi_2)$; they only motivate a one-sided monotone link. We therefore adopt the ordering preservation of Section~\ref{sec:overview} as a \textbf{working assumption} describing the structural property of $\tilde J$ that STPI exploits, and validate it empirically in Section~\ref{sec:ablation_analysis}: privileged rollouts that raise $Q$ and $\Pr[z=\text{success}]$ consistently yield higher $J$, while ablating either factor degrades $J$.

\emph{Remark on $\lambda_1, \lambda_2$.} They are analytical coefficients, not hyperparameters of Algorithm~\ref{alg:spi_operator}. STPI operates on the hardened indicator $\mathbf 1[Q\ge\tau]\cdot\mathbf 1[z=\text{success}]$, whose selection behavior is invariant to any positive rescaling of $(\lambda_1,\lambda_2)$; no tuning is performed or needed.

\paragraph{A.2.2~A one-step REINFORCE surrogate.}
For any $\pi_\theta(y\mid x)$ and non-negative $\tilde R(x,y)$, treating the rollout as a collection of single-step decisions with a \emph{fixed} input distribution $d(x)$ (i.e., ignoring $\nabla_\theta d^{\pi_\theta}$), the one-step policy gradient is
\begin{equation}
\label{eq:reinforce}
\nabla_\theta \tilde J^{\mathrm{1\text{-}step}}(\pi_\theta)
\;=\; \mathbb{E}_{x \sim d,\, y \sim \pi_\theta(\cdot\mid x)}
\big[\, \tilde R(x, y)\,\nabla_\theta \log \pi_\theta(y \mid x) \big].
\end{equation}
For Stage 1, $x=o_t$ and $y=(w_t,a_t)$; Stage 2 uses the post-failure input and structured target defined in Section~\ref{sec:distillation}. Equation~\eqref{eq:reinforce} applies to either $(x,y)$ format and is used only as a working bandit-style surrogate.

\paragraph{A.2.3~Gradient of filtered SFT on a fixed rollout buffer.}
For either stage, STPI's filter $\mathcal{G}$ requires the generated reasoning to satisfy $Q\geq\tau$ and its candidate action to execute successfully (with Stage 2 triggered by a preceding failure). The filter is evaluated on samples drawn by the augmented policy at the start of each iteration; once the buffer is fixed, the NLL is computed w.r.t.\ a distribution independent of $\theta$. Let $p_{\mathcal G}$ denote this filtered buffer distribution and $Z_{\mathcal G}\in(0,1]$ the acceptance rate at rollout time. Then
\begin{align}
\mathcal L_{\mathrm{SFT}}(\theta)
&\;=\; -\,\mathbb{E}_{(x,y) \sim p_{\mathcal G}}\!\big[\log \pi_\theta(y \mid x)\big],\\
\label{eq:nabla_sft}
-\nabla_\theta \mathcal L_{\mathrm{SFT}}(\theta)
&\;=\; \tfrac{1}{Z_{\mathcal G}}\,
         \mathbb{E}_{x \sim d,\, y \sim \pi_{\theta_{\mathrm{rollout}}}}
         \!\big[\mathbf 1_{\mathcal G}(x,y)\,\nabla_\theta \log \pi_\theta(y \mid x)\big].
\end{align}

\paragraph{A.2.4~Filtered NLL is proportional to a binary-reward score-function surrogate.}
With the hardened proxy $\tilde R_{\mathrm{bin}}(x,y) := \mathbf 1[Q\ge\tau]\cdot\mathbf 1[z=\text{success}] = \mathbf 1_{\mathcal G}(x,y)$, substituting into Eq.~\eqref{eq:reinforce} yields
\begin{equation}
\label{eq:equiv_reinforce}
\nabla_\theta \tilde J^{\mathrm{1\text{-}step}}_{\mathrm{bin}}(\pi_\theta)
\;=\; Z_{\mathcal G}\,\big({-}\nabla_\theta \mathcal L_{\mathrm{SFT}}(\theta)\big),
\end{equation}
i.e.\ the filtered-NLL gradient differs from the binary-reward one-step REINFORCE surrogate only by the positive scalar $Z_{\mathcal G}$, which is absorbed by the optimizer's learning rate. Combined with the working ordering assumption, ascending this surrogate heuristically correlates with improving $J$; the empirical evidence is in Sections~\ref{sec:main_results} and~\ref{sec:ablation_analysis}.

\paragraph{A.2.5~A general AWBC view.}
STPI is a particular case of \emph{advantage-weighted behavior cloning} (AWBC):
\begin{equation}
\label{eq:awbc}
-\nabla_\theta \mathcal L_{\mathrm{AWBC}}(\theta)
\;=\; \mathbb{E}_{(x,y) \sim \pi_{\theta_{\mathrm{rollout}}}}\!\big[f\big(\tilde R(x,y)\big)\,
                                       \nabla_\theta \log \pi_\theta(y \mid x)\big],
\end{equation}
with $f(r) = \mathbf 1[r > 0]$ recovering filtered SFT, and $f(r) = \exp(r/\beta)$ recovering AWR/CRR.

\paragraph{Simplifying assumptions.}
The equivalence above relies on: (a) a \emph{fixed rollout buffer} per iteration (refreshed across iterations); (b) a positive acceptance rate $Z_{\mathcal G}>0$; and (c) a one-step surrogate that drops $\nabla_\theta d^{\pi_\theta}$, as is standard in bandit-style score-function analyses of behavior cloning.

\subsection{Environment Details}
\label{app:env}

We describe the three games in order of increasing complexity. In all of them the policy receives only the current rendered frame and selects one action from a discrete, game-specific set; MiniHack additionally provides a short textual action--outcome history, but no past images. The privileged state is appended to the prompt as text during training rollouts only.

\paragraph{A.3.1~ProcGen-bigfish.}
The agent controls a fish that grows by eating strictly smaller fish and dies on contact with a larger one; a level is completed once 30 fish have been eaten, which yields $+1$ per fish and a $+10$ completion bonus. The observation is the native $512 \times 512$ RGB frame exposed by ProcGen, falling back to the standard $64 \times 64$ observation when the high-resolution buffer is unavailable, resized by nearest-neighbour interpolation; no textual history is added. The nine actions are:

\begin{center}
\footnotesize
\begin{tabular}{clclcl}
\toprule
\textbf{ID} & \textbf{Action} & \textbf{ID} & \textbf{Action} & \textbf{ID} & \textbf{Action}\\
\midrule
0 & UP    & 3 & RIGHT & 6 & UP\_RIGHT\\
1 & DOWN  & 4 & NOOP  & 7 & DOWN\_LEFT\\
2 & LEFT  & 5 & UP\_LEFT & 8 & DOWN\_RIGHT\\
\bottomrule
\end{tabular}
\end{center}

The privileged block has six fields: the agent's size bucket, the direction and distance of the nearest smaller and of the nearest larger fish, the fastest approaching and escaping move, and a safe direction. Directions follow the game's axis-aligned bounding-box predicate, so that \texttt{left}/\texttt{right} (resp.\ \texttt{up}/\texttt{down}) means the two boxes already overlap on the other axis and a single step therefore eats or dies. We evaluate \rev{32} episodes on held-out seeds, each capped at $1{,}500$ steps. \emph{Winning rate} is the fraction of episodes reaching the 30-fish quota; an action counts as successful when it eats a fish or, for a non-\texttt{NOOP} move, changes the agent's position.

\paragraph{A.3.2~MiniHack.}
MiniHack exposes a large suite of short-horizon NetHack skills as separate tasks; we evaluate on ten of them. The agent sees only the $9 \times 9$ tile crop centred on its character, rendered at $144 \times 144$ and upscaled to $288 \times 288$, together with a five-step textual action history reporting whether each previous action succeeded. Unlike the other two games the action set is task-dependent: navigation tasks expose the eight compass moves; skill tasks add \texttt{PICKUP}, one task-specific item command (\texttt{QUAFF}, \texttt{ZAP} or \texttt{WEAR}) and \texttt{FIRE}, which answers the game's directional prompt; the maze task further adds \texttt{OPEN}, \texttt{KICK}, \texttt{SEARCH} and \texttt{EAT}. We use the following ten tasks:

\begin{center}
\footnotesize
\begin{tabular}{lcc}
\toprule
\textbf{Task} & \textbf{Actions} & \textbf{Max steps}\\
\midrule
WoD-Easy-Restricted                        & 11 & 80\\
LavaCross-Levitate-Potion-Pickup-Restricted & 11 & 160\\
SimpleCrossingS11N5                        & 8  & 40\\
Levitate-Potion-Restricted                 & 11 & 100\\
Freeze-Wand-Restricted                     & 11 & 100\\
Levitate-Boots-Restricted                  & 11 & 100\\
LavaCrossingS9N2                           & 8  & 40\\
Room-Trap-5x5                              & 8  & 40\\
Room-Monster-15x15                         & 8  & 120\\
ExploreMaze-Hard-Mapped                    & 12 & 200\\
\bottomrule
\end{tabular}
\end{center}

Each step cap is $0.4\times$ the task's native budget clipped to $[40, 300]$, raised where a measured optimal solution would otherwise leave a fallible agent too little slack. The privileged prompt adds a natural-language rendering of the dungeon view, vitals, inventory and last game message. We evaluate 16 episodes per task on held-out seeds (160 episodes in total) and report the macro-average over tasks; an episode counts as a win when it terminates with a positive task reward.

\paragraph{A.3.3~Crafter.}
We build on the JAX-based Craftax re-implementation of Crafter, using its \texttt{craftax\_classic} branch (\texttt{envs/Craftax/craftax/craftax\_classic}). An episode is a procedurally generated $64 \times 64$ top-down 2D world in which the agent must manage health, food, drink and energy while progressing through a tool tech-tree. The episode terminates either when health reaches zero or after $10{,}000$ steps. We evaluate 16 episodes on held-out seeds. The agent selects one of the 17 discrete actions below at each step:

\begin{table}[h]
\centering
\footnotesize
\setlength{\tabcolsep}{4pt}
\begin{tabular}{clccl}
\toprule
\textbf{ID} & \textbf{Action}                         &   & \textbf{ID} & \textbf{Action} \\
\midrule
0           & NOOP -- do nothing                      & ~ & 9           & PLACE\_FURNACE -- place a furnace (1 stone) \\
1           & LEFT  -- move left                      & ~ & 10          & PLACE\_PLANT -- plant a sapling on grass \\
2           & RIGHT -- move right                     & ~ & 11          & MAKE\_WOOD\_PICKAXE -- at a table \\
3           & UP    -- move up                        & ~ & 12          & MAKE\_STONE\_PICKAXE -- at a table \\
4           & DOWN  -- move down                      & ~ & 13          & MAKE\_IRON\_PICKAXE -- at table+furnace \\
5           & DO    -- interact with the front tile   & ~ & 14          & MAKE\_WOOD\_SWORD -- at a table \\
6           & SLEEP -- sleep to restore energy        & ~ & 15          & MAKE\_STONE\_SWORD -- at a table \\
7           & PLACE\_STONE -- place a stone (1 stone) & ~ & 16          & MAKE\_IRON\_SWORD -- at table+furnace \\
8           & PLACE\_TABLE -- place a table (2 wood)  & ~ &             & \\
\bottomrule
\end{tabular}
\end{table}

DO is a context-sensitive action: depending on the tile in front of the agent and the tool held, it chops trees, mines stone/coal/iron/diamond, drinks water, collects saplings, eats cows, or attacks mobs. The same action index is therefore reused for \emph{any} environment interaction.

\paragraph{A.3.4~Crafter achievements.}
The environment defines 22 achievements, enumerated in the order below. Each achievement carries a fixed difficulty weight:

\begin{table}[h]
\centering
\footnotesize
\setlength{\tabcolsep}{4pt}
\begin{tabular}{clcclc}
\toprule
\textbf{ID} & \textbf{Achievement} & \textbf{Weight} & \textbf{ID} & \textbf{Achievement} & \textbf{Weight} \\
\midrule
0           & COLLECT\_WOOD        & 1               & 11          & EAT\_PLANT           & 2 \\
1           & PLACE\_TABLE         & 2               & 12          & DEFEAT\_SKELETON     & 4 \\
2           & EAT\_COW             & 2               & 13          & MAKE\_STONE\_PICKAXE & 4 \\
3           & COLLECT\_SAPLING     & 1               & 14          & MAKE\_STONE\_SWORD   & 4 \\
4           & COLLECT\_DRINK       & 1               & 15          & WAKE\_UP             & 1 \\
5           & MAKE\_WOOD\_PICKAXE  & 3               & 16          & PLACE\_FURNACE       & 3 \\
6           & MAKE\_WOOD\_SWORD    & 3               & 17          & COLLECT\_COAL        & 2 \\
7           & PLACE\_PLANT         & 1               & 18          & COLLECT\_IRON        & 3 \\
8           & DEFEAT\_ZOMBIE       & 4               & 19          & COLLECT\_DIAMOND     & 5 \\
9           & COLLECT\_STONE       & 1               & 20          & MAKE\_IRON\_PICKAXE  & 4 \\
10          & PLACE\_STONE         & 1               & 21          & MAKE\_IRON\_SWORD    & 4 \\
\bottomrule
\end{tabular}
\end{table}

Heavier weights mark harder tiers (combat, iron-tier crafting, diamond collection), reflecting the long prerequisite chain in Crafter's tech-tree.

\paragraph{A.3.5~Crafter reward.}
Per step, the environment produces a scalar reward by combining (i) an achievement-unlock bonus weighted by the table above, (ii) a health delta, (iii) a small per-step survival bonus, and (iv) a death penalty. Let $a_{i,t} \in \{0,1\}$ indicate whether the $i$-th achievement is unlocked at step $t$ and $\Delta a_{i,t} = a_{i,t} - a_{i,t-1}$, let $h_t$ be the player's health, and let $\mathbf 1[\text{alive}_t]$, $\mathbf 1[\text{died}_t]$ flag the alive/death transitions. The reward is
\begin{equation}
\label{eq:craftax_reward}
r_t \;=\; \sum_{i=0}^{21} w_i \cdot \Delta a_{i,t}
       \;+\; \kappa_h \cdot (h_t - h_{t-1})
       \;+\; \rho_{\mathrm{surv}} \cdot \mathbf 1[\text{alive}_t]
       \;+\; \rho_{\mathrm{death}} \cdot \mathbf 1[\text{died}_t],
\end{equation}
with $w_i$ taken from the weight column of the table in A.3.4, and $\kappa_h = 0.5$, $\rho_{\mathrm{surv}} = 0.1$, $\rho_{\mathrm{death}} = 0$ matching the default \texttt{EnvParams} used in all of our experiments. Each achievement contributes its weight at most once per episode, so the dominant component of the episodic return comes from the achievement bonus. The episodic \emph{Game Reward} reported in Section~\ref{sec:main_results} is the sum of $r_t$ over a full episode; \emph{Achievement Counts} is the number of distinct achievements with $a_{i,T} = 1$ at episode end.

\paragraph{A.3.6~Evaluation metrics.}
Four metrics are defined identically in all three games. \textit{Reasoning Hallucination Rate} is $1 - Q(w_t, s_t)$ averaged over evaluated steps, where $Q$ is the reasoning--state match rate of Section~\ref{sec:rollout} computed against the same privileged attributes used for filtering. \textit{Action Success Rate} is the fraction of executed actions the environment accepts, using the per-game criteria given above. \textit{Game Reward} is the environment return accumulated over an episode. \textit{Train Data} counts the supervised samples consumed by each method. \textit{Survival Steps}, reported for bigfish and Crafter, is the number of steps before death or the step cap. The remaining entries of Table~\ref{tab:main_results} are game-specific progress measures: winning rate for bigfish and MiniHack, and for Crafter the achievement count together with the tech-tree indicators \textit{Best Material}, \textit{Best Tool}, \textit{Best Weapon} and \textit{Best Defeated Creature}, which record how deep into the crafting hierarchy the agent progressed. All numbers are averaged over the evaluation episodes of the corresponding game.

\subsection{Baselines and Implementation Details}
\label{app:impl}

All trainable methods share the Qwen3-VL-8B-Instruct backbone and differ only in their supervision signal and update rule. \rev{Every method is evaluated on the same 32 held-out seeds in ProcGen-bigfish, 16 held-out seeds in Crafter, and 16 held-out seeds for each of the ten MiniHack tasks.}

\paragraph{Zero-shot VLMs.}
Qwen3-VL-8B-Ins is the \emph{un}-finetuned Qwen3-VL-8B-Instruct model, and Gemini-3.5-flash is queried through the Gemini API. In each environment both models use the same current-frame input, game-specific action specification and basic strategy prompt as STPI, but never receive privileged state; MiniHack additionally includes the same short textual action history used by all methods. Both models use greedy decoding (temperature $=0$, top-$p=1$), no in-context examples, and the failed-action feedback of Section~\ref{sec:inference}.

\paragraph{ProcGen-bigfish.}
The policy uses the nine-action prompt of Appendix~\ref{app:samples}, a maximum rollout length of $1{,}500$ steps and learning rate $1{\times}10^{-5}$. SFT demonstrations are generated by a rule-based expert. Evaluation uses \rev{32} held-out seeds.

\paragraph{MiniHack.}
The prompt exposes the task-specific 8--12 action set and corresponding task hint. Rollout limits are task-dependent (40--200 steps; Appendix~\ref{app:env}), and the learning rate is $1{\times}10^{-6}$. Rule-based experts generate SFT demonstrations separately for each task. We evaluate 16 episodes per task and macro-average over the ten tasks.

\paragraph{Crafter.}
The policy uses the 17-action prompt and strategy list of Appendix~\ref{app:samples}, a maximum rollout length of $10{,}000$ steps and learning rate $1{\times}10^{-6}$. SFT uses expert state--action pairs from a PPO-RNN teacher with superhuman performance, following~\citet{park2025crafterdojo}. Evaluation uses 16 held-out seeds.

\begin{table}[h]
\centering
\footnotesize
\setlength{\tabcolsep}{4pt}
\caption{Environment-specific settings. The learning rate applies to all trainable methods in the corresponding environment.}
\label{tab:env_hp}
\begin{tabular}{lccc}
\toprule
\textbf{Setting} & \textbf{ProcGen-bigfish} & \textbf{MiniHack} & \textbf{Crafter} \\
\midrule
Learning rate         & $1{\times}10^{-5}$ & $1{\times}10^{-6}$ & $1{\times}10^{-6}$ \\
Maximum rollout steps & $1{,}500$ & 40--200 (task-dependent) & $10{,}000$ \\
Evaluation episodes   & \rev{32} & 16 per task (160 total) & 16 \\
Action-set size       & 9 & 8--12 (task-dependent) & 17 \\
SFT data source       & Rule-based expert & Rule-based experts & PPO-RNN expert \\
\bottomrule
\end{tabular}
\end{table}

\paragraph{Shared training hyper-parameters.}
The remaining method-specific settings are shared across the three environments.

\begin{table}[h]
\centering
\footnotesize
\setlength{\tabcolsep}{4pt}
\caption{Training hyper-parameters shared across environments. All methods use the Qwen3-VL-8B-Instruct backbone. ``---'' means the entry does not apply.}
\label{tab:impl_hp}
\begin{tabular}{lcccc}
\toprule
\textbf{Hyper-parameter}              & \textbf{SFT}       & \textbf{GRPO}      & \textbf{GiGPO}     & \textbf{STPI (ours)} \\
\midrule
Fine-tuning scheme                    & Full               & Full               & Full               & Full \\
Optimizer / precision                 & AdamW / bf16       & AdamW / bf16       & AdamW / bf16       & AdamW / bf16 \\
LR scheduler / warm-up                & cosine / $0.1$     & constant           & constant           & cosine / $0.1$ \\
Per-device batch size                 & $4$                & $1$ (micro)        & $1$ (micro)        & $4$ \\
Gradient-accumulation steps           & $1$                & ---                & ---                & $1$ \\
Mini-batch size                       & ---                & $8$                & $8$                & --- \\
Rollout batch size                    & ---                & $8$                & $8$                & --- \\
GPUs / nodes                          & 8 / $1$            & $8$ / $1$          & $8$ / $1$          & 8 / $1$ \\
Training epochs / iters               & $1$ epoch          & $50$ epochs        & $50$ epochs        & --- \\
Max prompt / response length          & $4096$ / ---       & $4096$ / $512$     & $4096$ / $512$     & $4096$ / $256$ \\
Rollout group size $n$                & ---                & $8$                & $8$                & --- \\
Sampling temperature (rollout)        & ---                & $0.4$              & $0.4$              & $0.7$ \\
KL-loss coeff.\ $\beta_{\mathrm{KL}}$ & ---                & $0.04$             & $0.04$             & --- \\
Unparseable-action penalty            & ---                & $0.1$              & $0.1$              & --- \\
Reasoning filter $\tau$               & ---                & ---                & ---                & 0.7 \\
Replay base $\alpha$                  & ---                & ---                & ---                & 0.2 \\
Replay decay $\beta$                  & ---                & ---                & ---                & 0.8 \\
\bottomrule
\end{tabular}
\end{table}

\begin{table*}[t]
\centering
{\color{revisiondarkred}
\caption{\textbf{End-to-end training cost.} For STPI, the first count is the total number of environment interactions before filtering and the parenthesized count is the number of retained samples used for self-distillation. Generated tokens are counted before filtering. GPU hours include rollout, reflection, state parsing/filtering, and optimization; all measurements use an $8\times$ NVIDIA H20 setup. SFT uses pre-collected expert demonstrations, so its generated-token count is zero and its GPU hours cover training only. For the RL baselines, a rollout is terminated early when the agent is detected executing the same invalid action for 10 consecutive steps, so that uninformative rollouts do not continue to the environment step cap.}
\label{tab:end_to_end_cost}
\small
\setlength{\tabcolsep}{6pt}
\begin{tabular}{llrrr}
\toprule
\textbf{Method} & \textbf{Environment} & \shortstack{\textbf{Total samples /}\\\textbf{environment interactions}} & \shortstack{\textbf{Generated tokens}\\\textbf{(pre-filter)}} & \textbf{GPU hours} \\
\midrule
\multirow{3}{*}{SFT}
  & Bigfish  & 15k  & 0   & 5 \\
  & MiniHack & 18k  & 0   & 8 \\
  & Crafter  & 100k & 0   & 30 \\
\midrule
\multirow{3}{*}{GRPO}
  & Bigfish  & 120k & 30M & 180 \\
  & MiniHack & 242k & 21M & 200 \\
  & Crafter  & 144k & 50M & 420 \\
\midrule
\multirow{3}{*}{GiGPO}
  & Bigfish  & 127k & 32M & 190 \\
  & MiniHack & 230k & 21M & 190 \\
  & Crafter  & 150k & 52M & 440 \\
\midrule
\multirow{3}{*}{STPI (full)}
  & Bigfish  & 23k (15k retained) & 3.4M & 43 \\
  & MiniHack & 25k (18k retained) & 4.4M & 48 \\
  & Crafter  & 47k (30k retained) & 11M  & 80 \\
\bottomrule
\end{tabular}
}
\end{table*}

\begin{figure*}[t]
\centering
\includegraphics[width=0.92\linewidth]{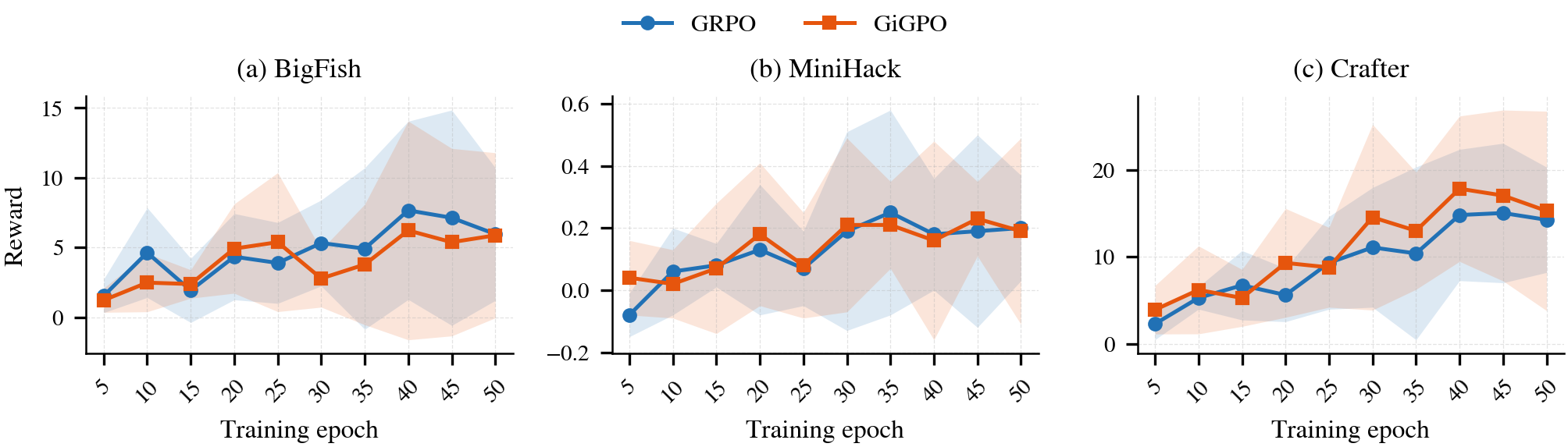}
\caption{\rev{\textbf{Training-rollout reward curves for GRPO and GiGPO.} Each epoch collects 64 rollout episodes. Every marker pools the current and preceding four epochs (320 episodes total) and reports their mean episode return; shading denotes one sample standard deviation. Both RL baselines largely converge within the 50-epoch training budget across all three environments.}}
\label{fig:rl_train_curves}
\end{figure*}

\textbf{SFT} supervises only the action token from the environment-specific expert sources above. \textbf{GRPO}~\citep{shao2024deepseekmath} uses episode-level game reward as the sole signal, with group-relative advantage estimation and a KL penalty to the reference policy. \textbf{GiGPO}~\citep{feng2025group} replaces the episode reward of GRPO with dense per-step game reward. \rev{Figure~\ref{fig:rl_train_curves} shows the training-rollout reward curves of both RL baselines; GRPO and GiGPO largely converge within the 50-epoch budget on all three environments.} \textbf{STPI} uses the conditional two-stage rollout and filtered self-distillation in Algorithm~\ref{alg:spi_operator}: at each iteration it mixes the current filtered samples with an experience-replay buffer sampled at rate $\rho_j^{(k)} = \alpha \cdot \beta^{k-j-1}$, then minimizes the NLL loss of Section~\ref{sec:distillation}. At inference time, all trained methods use the same game-specific base prompts and current-frame visual input; GRPO, GiGPO and STPI receive failed-action feedback, while SFT omits it because its demonstrations contain no environment outcomes.

\begin{revision}
\paragraph{Additional robustness results.}
We further examine sensitivity to the training seed and backbone size on ProcGen-bigfish. Table~\ref{tab:bigfish_training_seeds} reports three independent training runs, each evaluated on the same 32 held-out test seeds. The across-training-seed standard deviation is 0.85 for SFT and 1.31 for STPI (full). Table~\ref{tab:bigfish_model_scale} shows that STPI consistently outperforms SFT from 2B to 32B parameters; the larger degradation at 2B is consistent with STPI relying on the base model to generate high-quality privileged reasoning traces.
\end{revision}

\begin{table*}[t]
\centering
{\color{revisiondarkred}
\begin{minipage}[t]{0.48\linewidth}
\centering
\captionof{table}{\textbf{Bigfish results across training seeds.} Each entry is test-episode mean $\pm$ sample standard deviation over 32 held-out seeds. The last row is the sample standard deviation across the three reported means.}
\label{tab:bigfish_training_seeds}
\small
\setlength{\tabcolsep}{5pt}
\begin{tabular}{lcc}
\toprule
\textbf{Training run} & \textbf{SFT} & \textbf{STPI (full)} \\
\midrule
Seed 0 & $5.41 \pm 7.28$ & $13.88 \pm 18.12$ \\
Seed 1 & $4.28 \pm 7.87$ & $15.41 \pm 18.31$ \\
Seed 2 & $5.94 \pm 5.90$ & $12.81 \pm 17.82$ \\
\midrule
Across-seed std. & 0.85 & 1.31 \\
\bottomrule
\end{tabular}
\end{minipage}
\hfill
\begin{minipage}[t]{0.48\linewidth}
\centering
\captionof{table}{\textbf{Backbone scaling on Bigfish.} Average reward over 32 held-out test seeds.}
\label{tab:bigfish_model_scale}
\small
\setlength{\tabcolsep}{7pt}
\begin{tabular}{lcc}
\toprule
\textbf{Backbone} & \textbf{SFT} & \textbf{STPI (full)} \\
\midrule
Qwen3-VL-2B  & 4.35 & 8.13 \\
Qwen3-VL-8B  & 5.41 & 13.88 \\
Qwen3-VL-32B & 5.78 & 14.91 \\
\bottomrule
\end{tabular}
\end{minipage}
}
\end{table*}

\end{document}